\documentclass{article}
\ifdefined\pdfminorversion\pdfminorversion=7\relax\fi
\usepackage{ijcai27}

\usepackage{times}
\usepackage{soul}
\usepackage{url}
\usepackage[hidelinks]{hyperref}
\usepackage[utf8]{inputenc}
\usepackage[small]{caption}
\usepackage{graphicx}
\usepackage{amsmath}
\usepackage{amsthm}
\usepackage{booktabs}
\usepackage{algorithm}
\usepackage{algorithmic}
\hypersetup{
    pdftitle={Delineating Metropolitan Areas from Nighttime Light Imagery via Temporally Persistent Activity Segmentation},
    pdfauthor={Longhua Zou, Yunxi Qiu}
}

\title{Delineating Metropolitan Areas from Nighttime Light Imagery via\\Temporally Persistent Activity Segmentation}

\author{%
    Longhua Zou$^{1}$\qquad Yunxi Qiu$^{2,*}$%
    \affiliations
    $^{1}$\,The Hong Kong University of Science and Technology (Guangzhou)\\
    $^{2}$\,Zhejiang University%
    \emails
    {\normalsize $^{*}$\,Corresponding author}%
}

\begin{document}

\maketitle
\pagestyle{plain}
\thispagestyle{plain}

\begin{abstract}
Delineating metropolitan areas is a central task in urban economics because labor markets often extend beyond administrative boundaries.
Where commuting data are scarce, monthly nighttime light imagery helps trace economic activity.
The challenge is to distinguish persistent spatial patterns from fluctuations in brightness.
We introduce Temporally Persistent Activity Segmentation (TPAS), a self-supervised method that couples cross-month prediction with spatial consensus.
By predicting brightness in unseen months, TPAS learns recurring patterns of activity.
Aligning features across complementary sets of months helps preserve urban edges.
We compare TPAS with alternative methods across multiple years in mainland China, using classical urban economic theories to evaluate the resulting metropolitan boundaries and centers.
Tests on geographically held-out imagery evaluate the learned features, while ablations isolate the contribution of each mechanism.
We show how the resulting maps can help local governments coordinate transit across cities, allocate healthcare resources, and choose locations for emergency supply centers.
\end{abstract}

\section{Introduction}
\label{sec:introduction}

A metropolitan area comprises an urban core and the surrounding communities that share its labor market~\cite{moreno-monroy-et-al:world-metros}.
Metropolitan delineation, the task of mapping the extent of this labor market, remains a central challenge in urban economics.
Because commuting often extends beyond municipal boundaries, relying on administrative units can distort estimates of city size and the wage premium associated with larger cities~\cite{bosker-et-al:definition-matters}.
Economically meaningful boundaries also help local governments coordinate public transit and healthcare across jurisdictions.
In developed economies, researchers commonly use commuting flows to delineate metropolitan areas.
In developing economies such as China, limited access to nationwide commuting data has prompted researchers to explore nighttime light imagery as an alternative~\cite{dingel-et-al:cities-lights-skills}.

Nighttime light images record the brightness of the earth's surface as observed by satellites after dark.
The distribution of light reveals how economic activity varies across space and time, supporting valuable economic researches such as income growth estimation~\cite{henderson-et-al:growth-outer-space} and urban expansion tracking~\cite{liu-et-al:china-urban-expansion}.
To delineate metropolitan areas, Dingel et al.~\shortcite{dingel-et-al:cities-lights-skills} group communities within contiguous areas of light above a fixed threshold.
The same annual mean brightness can arise from steady, low-intensity lighting or brief periods of intense illumination.
A fixed cutoff on this mean therefore cannot establish whether the light connecting adjacent settlements persists across months.

Three key challenges motivate our study.
\textbf{First}, existing deep learning methods for satellite imagery lack a training objective tailored to metropolitan delineation from monthly nighttime lights.
A model trained to reconstruct masked patches~\cite{cong-et-al:satmae} can rely on nearby pixels without learning which spatial patterns recur across months.
\textbf{Second}, few studies test metropolitan boundaries against multiple classical theories of urban economics over successive years.
These tests help establish whether the boundaries capture the distribution of population and economic activity both across and within cities.
\textbf{Third}, delineating metropolitan areas that consistently exhibit these economic regularities remains an open challenge in China, the world's largest developing economy.
Regional differences in brightness at the urban fringe~\cite{liu-et-al:china-light-thresholds} make it difficult for a single threshold to retain dim suburbs while separating adjacent urban cores.
We therefore focus on the 31 provincial-level divisions of mainland China covered by our population and economic data, excluding other regions belonging to China.

\begin{figure*}[t]
\vspace{-0.8em}
    \centering
    \includegraphics[width=0.525\textwidth]{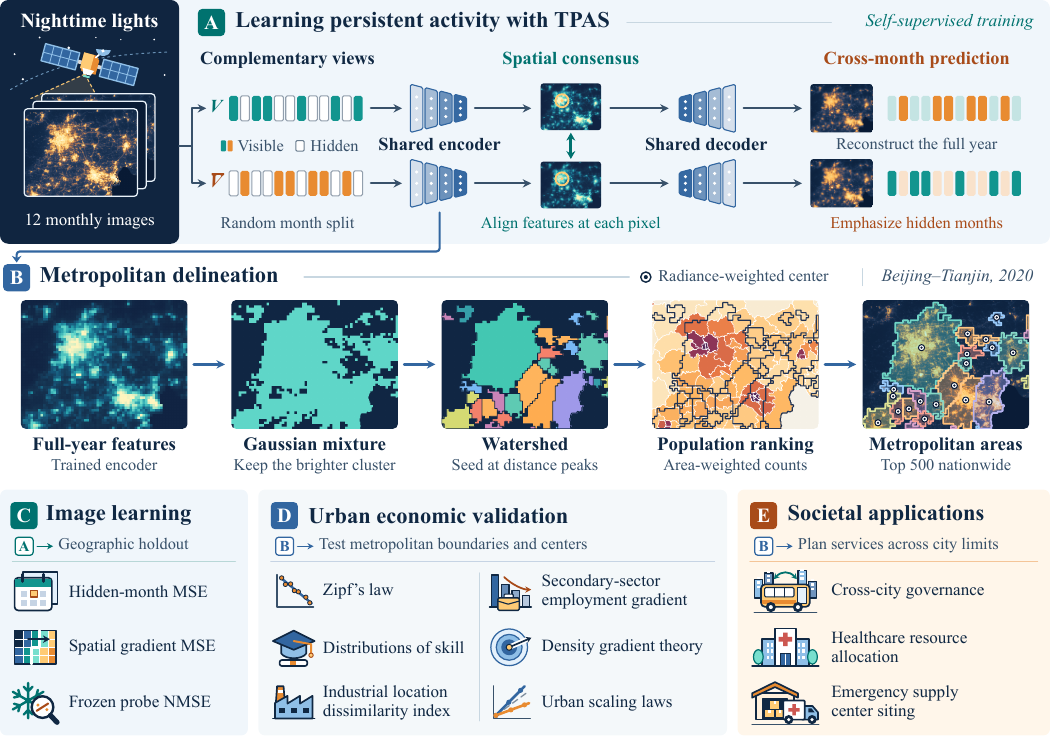}
    \vspace{-0.4em}
    \caption{TPAS learns persistent activity from monthly nighttime lights (A) to delineate metropolitan areas (B). We test the learned features on held-out imagery (C), assess boundaries and centers against urban economic theory (D), and illustrate three planning applications (E).}
    \label{overview_tpas}
\vspace{-0.4em}
\end{figure*}

We propose \emph{Temporally Persistent Activity Segmentation} (\textbf{TPAS}), which couples cross-month prediction with spatial consensus to identify persistent activity without labeled boundaries.
As the overall workflow shown in Figure~\ref{overview_tpas}, TPAS divides each year's 12 monthly images into two complementary sets and trains a shared network to reconstruct the full year from each set.
By emphasizing predictions for unseen months, TPAS encourages the network to learn recurring spatial patterns.
Since different features can yield similar reconstructions, TPAS also aligns each location's features across the two views.
This spatial consensus helps preserve urban edges as brightness fluctuates across months.
TPAS clusters features extracted from the full year to map the extent of persistent activity and uses a classical watershed~\cite{vincent-soille:watersheds} to separate neighboring urban cores.

We evaluate metropolitan boundaries and centers using six urban economic benchmarks.
\emph{Zipf's law} relates city population to rank, and \emph{distributions of skill} describe how educational attainment varies with city size.
The \emph{industrial location dissimilarity index} compares the county-level distributions of metropolitan land and industrial firms.
The \emph{secondary-sector employment gradient} and \emph{density gradient theory} describe how industrial employment and population densities decline with distance from urban centers.
\emph{Urban scaling laws} relate economic output and public services to population.
To relate metropolitan delineation quality to image learning, we evaluate hidden-month prediction and spatial gradient recovery on geographically held-out tiles.
A linear probe measures how well the frozen features preserve brightness and its gradients.
In every year from 2020 to 2024, TPAS meets all seven scaling conditions and matches the rank--size slope of $-1$ predicted by Zipf's law more closely than any of the nine baselines.
It also outperforms all six deep learning baselines on each of the three image tasks in every year.
Ablations show that cross-month prediction improves edge recovery and spatial consensus helps preserve local contrast.
Removing either mechanism moves the rank--size slope farther from $-1$.

Government statistical agencies provided the population and economic data through China's Seventh National Population Census and the China County Statistical Yearbook.
The AI researchers who developed TPAS collaborated with scholars from economic research institutes at Chinese universities to select the economic metrics and interpret the results. The societal impact demonstrated by TPAS has received preliminary positive recognition from relevant planning departments.

Our main contributions are threefold:
\textbf{(1)} We introduce TPAS, a self-supervised method that delineates metropolitan areas by learning persistent patterns of economic activity from monthly nighttime light imagery.
\textbf{(2)} We use TPAS to map 500 metropolitan areas in mainland China each year from 2020 to 2024. Across all five years, these areas exhibit patterns predicted by several classical theories of urban economics.
\textbf{(3)} We further demonstrate how these boundaries can support cross-city governance, guide healthcare resource allocation, and inform the siting of emergency supply centers.

\section{Related Work}
\label{sec:related-work}

\paragraph{Metropolitan delineation in urban economics.}
Delineating metropolitan areas is a central task in urban economics.
Splitting a labor market or merging distinct ones can distort estimates of the wage premium in larger cities~\cite{bosker-et-al:definition-matters}.
Boundary choices also affect the observed distribution of city sizes~\cite{rozenfeld-et-al:city-area-population} and the scaling of output with population~\cite{arcaute-et-al:constructing-cities,cottineau-et-al:diverse-cities}.
These regularities offer complementary tests of whether metropolitan boundaries capture economically meaningful units.
In developed countries, researchers commonly use commuting flows to identify communities that share an urban core's labor market~\cite{moreno-monroy-et-al:world-metros}.
Where commuting data are scarce, as in many developing countries, nighttime lights offer an alternative.
Dingel et al.~\shortcite{dingel-et-al:cities-lights-skills} group localities that share a contiguous area of light above a fixed threshold.
Their estimates for India broadly follow Zipf's law, which predicts that population is inversely proportional to rank.
In China, the world's largest developing country, the estimated rank--size slope varies with the threshold.
A low cutoff can merge distinct centers, while a high one can exclude dimmer suburbs.
Suitable cutoffs also vary across provinces and years~\cite{liu-et-al:china-light-thresholds}.
Other approaches in China rely on limited commuting data~\cite{mu-yeh:commuting-regions,chen-et-al:china-commuting} or combine lights with rare mobility and freight flows~\cite{ye-et-al:multiscale-boundaries}.
It remains an open challenge to delineate China's metropolitan areas from lights alone and consistently recover both Zipf's law and urban scaling patterns across years.

\paragraph{Nighttime lights and urban economic activity.}
Nighttime light imagery reveals how economic activity varies across space and time, making it especially valuable where official statistics are sparse~\cite{chen-nordhaus:luminosity-proxy,henderson-et-al:growth-outer-space}.
Economists use lights to study the geography of production~\cite{henderson-et-al:global-distribution} and estimate local GDP and its growth in China~\cite{zhang-gibson:china-county-lights,xu-et-al:china-urban-gdp}.
These estimates depend on the sensor and the spatial units used to aggregate observations~\cite{gibson-et-al:which-night-lights,chen-nordhaus:viirs-gdp}.
For metropolitan delineation, the spatial units themselves must be inferred.
Researchers track urban expansion through changes in lit area~\cite{liu-et-al:china-urban-expansion,gibson-et-al:china-urban-land} and map metropolitan footprints from consistently lit pixels~\cite{ch-et-al:nighttime-city-growth}.
At the urban fringe, annual averages can obscure whether a lit corridor connecting two settlements persists across months.
A dim corridor lit year-round can appear as bright as one illuminated intensely for only a few months.

\paragraph{Learning from satellite image time series.}
Recent models use temporal attention to capture seasonal patterns for crop classification and field segmentation~\cite{sainte-fare-garnot-landrieu:utae,tarasiou-et-al:tsvit}.
Some self-supervised methods learn consistent representations across augmented views of a single scene~\cite{saha-et-al:single-scene} or across seasons~\cite{manas-et-al:seco}.
Others recover corrupted observations~\cite{yuan-lin:sits-bert} or reconstruct masked patches in image sequences, as in SatMAE and SatSwinMAE~\cite{cong-et-al:satmae,nakayama-et-al:satswinmae}.
Scale-MAE and \mbox{SatMAE++} reconstruct imagery at multiple scales~\cite{reed-et-al:scale-mae,noman-et-al:satmae-pp}, while SelectiveMAE prioritizes informative patches~\cite{wang-et-al:selectivemae}.
Yet a model can reconstruct a masked patch from nearby pixels without learning whether a lit corridor reappears in other months.
These methods lack an objective tailored to delineating metropolitan areas from nighttime activity.
TPAS couples cross-month prediction with spatial consensus to learn consistent representations of each location from complementary sets of months.

\section{Nighttime Light Imagery and Metropolitan~Areas}
\label{sec:problem-formulation}

\begin{figure}[t]
\vspace{-0.8em}
    \centering
    \includegraphics[width=0.5\linewidth]{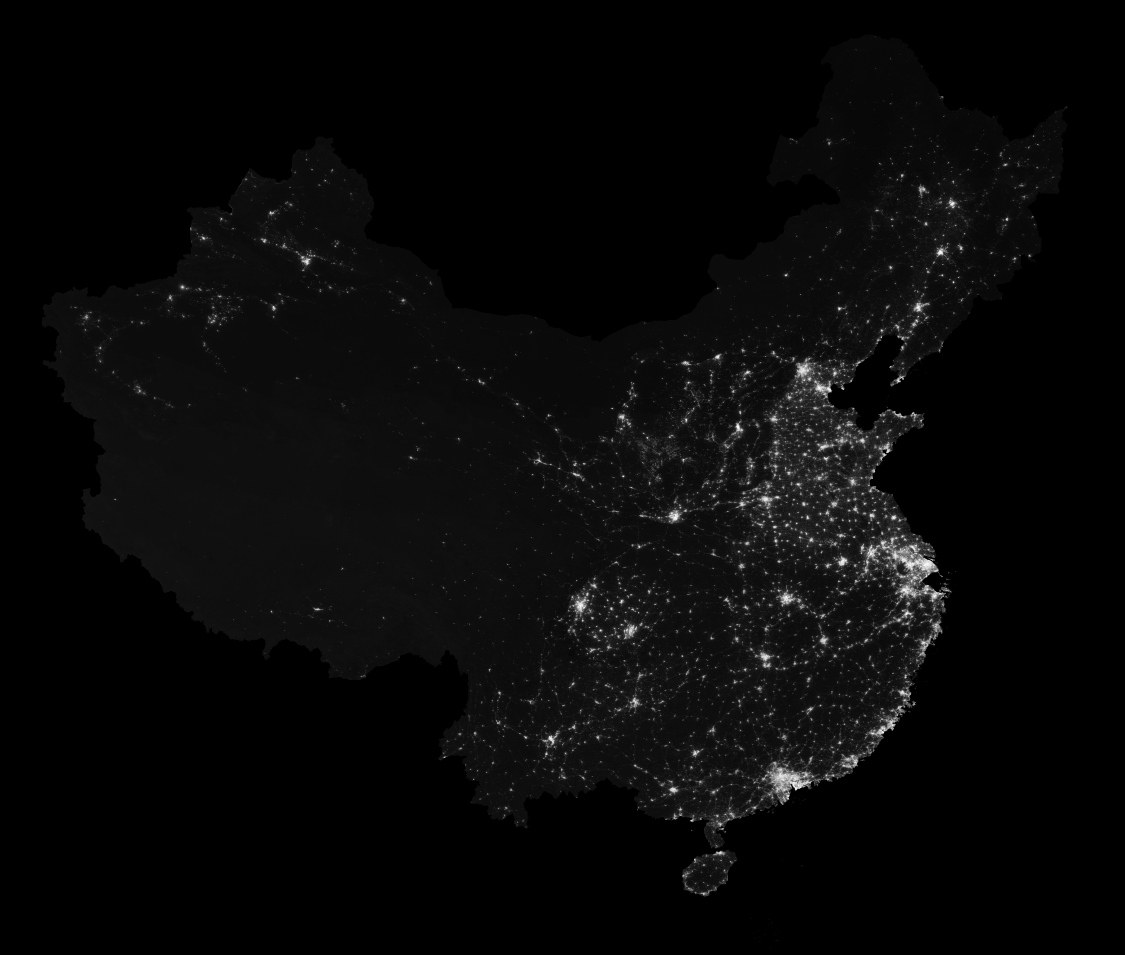}
    \vspace{-0.4em}
    \caption{Annual VIIRS composite of mainland China in 2020. Brighter pixels indicate higher nighttime radiance.}
    \label{fig:annual_viirs_2020}
\vspace{-0.4em}
\end{figure}

\paragraph{Monthly nighttime lights.}
We use 60 monthly nighttime light composites of mainland China from 2020 to 2024. 
The Earth Observation Group (EOG) produces these composites by averaging cloud-free observations from the Day/Night Band of the Visible Infrared Imaging Radiometer Suite (\mbox{VIIRS})~\cite{elvidge-et-al:viirs-nighttime-lights}.
Each pixel on our 1\,km equal-area grid records mean nighttime radiance, a measure of the light reaching the satellite.
Figure~\ref{fig:annual_viirs_2020} shows bright urban cores and fainter corridors in the 2020 annual composite.

\paragraph{Metropolitan area delineation.}
A metropolitan area comprises an urban core and surrounding communities that share its labor market.
We jointly segment each year's 12 monthly images into candidate regions.
To estimate a region's population, we sum the populations of overlapping administrative units, weighting each by the fraction of its area inside the region.
At the end of 2020, mainland China had 2,844 county-level and 38,741 township-level units~\cite{nbs:china-statistical-yearbook-2021}.
We derive estimates for 2020 from the county and township population of \emph{China's Seventh National Population Census}.
The \emph{China County Statistical Yearbook} provides county populations for 2021--2024 and economic data for all five years.
We rank regions by population, as in Gabaix~\shortcite{gabaix:zipf-cities}.
For each year and administrative level, we retain the 500 most populous candidates as metropolitan areas.
Following Dingel et al.~\shortcite{dingel-et-al:cities-lights-skills}, we test whether the resulting areas exhibit the spatial patterns of population and economic activity predicted by economic theory.

\section{Temporally Persistent Activity~Segmentation}
\label{sec:tpas}

The edge of a city can remain recognizable across months even as its lights brighten and fade. TPAS uses this observation to delineate metropolitan areas without annotated boundaries.
Its key idea is to couple cross-month prediction with spatial consensus.
A useful pattern helps predict light in unseen months and recurs at the same locations.
TPAS maps the footprint of persistent activity, separates neighboring cores, and retains the most populous regions (\mbox{Algorithm~\ref{alg:tpas}}).

\subsection{Learning Persistent Activity Across Months}
\label{sec:tpas-learning}

We first aggregate monthly radiance on a coarser grid and apply a logarithmic transform.
For each training tile, we randomly split the months into equally sized, disjoint sets $V$ and $\bar V$, yielding complementary views of the same area.
Let $x_{mi}$ denote the transformed brightness at location $i$ in month $m$ and $\bar{x}_i^S$ its mean over the visible months in view $S \in \{V, \bar V\}$.
We apply a shared nonlinear encoder $\phi$ to each observation and its absolute deviation from this mean, then average the monthly features to obtain
\begin{equation}
    u_i^S = \frac{1}{|S|}\sum_{m\in S}
    \phi\!\left(x_{mi},\,\lvert x_{mi}-\bar{x}_i^S\rvert\right).
    \label{eq:tpas-view}
\end{equation}
This preserves information about fluctuations that an annual average would obscure.
A shared convolutional encoder combines $u_i^S$ with features from near pixels to produce $z_i^S$, which describes how brightness varies across the neighborhood.

To learn which patterns recur, we use a shared decoder to predict brightness $\hat{x}_{mi}^S$ for the entire year from $z_i^S$.
Each month is visible in one view and hidden in the other, so the views provide prediction targets for one another.
With an entire image hidden for one month, the network infers its spatial structure from other months.
The reconstruction loss is
\begin{equation}
    \mathcal{L}_{\mathrm{rec}}(S) =
    \frac{\sum_{i,m} w_{mi}^S(\hat{x}_{mi}^S-x_{mi})^2}
         {\sum_{i,m} w_{mi}^S}.
    \label{eq:tpas-rec}
\end{equation}
The sums cover all twelve months and all valid locations.
The weights $w_{mi}^S$ are set in advance to emphasize those hidden months and locations with high annual mean brightness.

Different features can yield similar reconstructions.
Since TPAS clusters the features themselves to draw boundaries, we pair cross-month prediction with spatial consensus, aligning the representations of each location across views.
For valid locations $\mathcal{I}$ and feature dimension $C$, the consensus loss is
\begin{equation}
    \mathcal{L}_{\mathrm{con}} =
    \frac{1}{C|\mathcal{I}|}\sum_{i\in\mathcal{I}}
    \left\lVert z_i^V-z_i^{\bar V}\right\rVert_2^2 .
    \label{eq:tpas-consensus}
\end{equation}
With consensus weight $\lambda$, the joint objective is
\begin{equation}
    \mathcal{L} =
    \frac{\mathcal{L}_{\mathrm{rec}}(V)+
          \mathcal{L}_{\mathrm{rec}}(\bar V)}{2}
    +\lambda\mathcal{L}_{\mathrm{con}}.
    \label{eq:tpas-joint}
\end{equation}

Consider the transition from a dim suburb to open land.
The recurring drop in brightness at this transition helps each view predict the other.
Consensus encourages both views to locate this edge at the same pixels while allowing features on opposite sides to differ.
A brief flare in only one view offers little evidence for extending the metropolitan boundary.

\begin{algorithm}[t]
\caption{Metropolitan delineation with TPAS}
\label{alg:tpas}
\linespread{1.16}\small
\textbf{Input}\enspace Monthly brightness $x_{mi}$ and population by unit\par\smallskip
\begin{algorithmic}[1]
    \item[] \textbf{Learn persistent activity}\smallskip
    \FOR{each batch with random month splits $(V,\bar V)$}
        \STATE \makebox[7em][l]{Prediction}%
            $u_i^S \to z_i^S \to \hat{x}_{mi}^S,\quad S\in\{V,\bar V\}$ \hfill\eqref{eq:tpas-view}%
        \STATE \makebox[7em][l]{Reconstruction}%
            $(x_{mi},\hat{x}_{mi}^S,w_{mi}^S)\mapsto\mathcal{L}_{\mathrm{rec}}(S)$ \hfill\eqref{eq:tpas-rec}%
        \STATE \makebox[7em][l]{Consensus}%
            $(z_i^V,z_i^{\bar V})\mapsto\mathcal{L}_{\mathrm{con}}$ \hfill\eqref{eq:tpas-consensus}%
        \STATE \makebox[7em][l]{Joint update}Minimize $\mathcal{L}$ over shared weights \hfill\eqref{eq:tpas-joint}%
    \ENDFOR
    \smallskip
    \item[] \textbf{Identify the active footprint}\smallskip
    \STATE Infer $z_i^S$ and $\hat{x}_{mi}^S$ from all months ($S=V\cup\bar V$)
    \STATE Cluster standardized $z_i^S$ with a two-cluster Gaussian mixture
    \STATE Keep the cluster with higher mean $\hat{x}_{mi}^S$
    \smallskip
    \item[] \textbf{Separate and rank regions}\smallskip
    \STATE Seed a watershed at peaks of the distance map
    \RETURN the 500 most populous regions and their centers
\end{algorithmic}
\end{algorithm}

\subsection{Delineating Metropolitan Areas}
\label{sec:tpas-delineation}

We select the model with the lowest hidden-month prediction error on geographically validation tiles and use it to encode all months together.
We then fit a two-cluster Gaussian mixture to that year's standardized spatial features $z_i^S$.
The cluster with higher mean reconstructed brightness defines the active footprint, as the candidate activity regions.
Notice that a steadily lit suburb and an intermittently lit site can have the same annual mean brightness, and a fixed cutoff on this mean gives them the same label.
Clustering can distinguish them effectively using monthly variation and spatial context.

A narrow strip of light can join two urban cores in a single footprint.
To separate them, we use the watershed algorithm~\cite{vincent-soille:watersheds}.
We measure each active pixel's distance to the nearest pixel outside the footprint.
The distance map peaks inside the cores and dips along the strip.
We select well-separated peaks as seeds and invert the map so that each seed lies at the bottom of a basin.
Each region expands from seed as if water were rising in the basin.
A boundary forms where regions meet, typically across the strip.

Finally, we map the regions back to the original grid.
We compute each region's radiance-weighted center as a weighted average of its pixel coordinates.
Each pixel's weight equals its annual mean radiance, so brighter pixels contribute more.
We retain the 500 most populous regions as described in Section~\ref{sec:problem-formulation}.
Further details about the TPAS implementation and hyperparameter settings are provided in Appendix~\ref{sec:tpas-details}.

\section{Experiments}
\label{sec:experiments}

\subsection{Urban Economic Metrics}
\label{subsec:urban-economic-metrics}

We assess the validity of metropolitan boundaries using the following six classical urban economic theories, covering city size distributions, skill sorting, industrial location, employment and population density gradients, and urban scaling.

\paragraph{Zipf's law.}
Metropolitan area population is approximately inversely proportional to rank~\cite{zipf:least-effort}.
Let $P_r$ denote the population of the $r$th largest metropolitan area. We fit
\begin{equation}
    \ln(r-\tfrac{1}{2})=\alpha+\beta\ln P_r+\varepsilon_r.
    \label{eq:zipf}
\end{equation}
We report $\hat\beta$ and the two-sided $p$-value for testing $\beta=-1$.
A slope near $-1$ suggests that the boundaries successfully preserve the reasonable relative sizes of large and small cities.

\paragraph{Distributions of skill.}
Highly skilled residents concentrate disproportionately in larger cities~\cite{davis-dingel:comparative-advantage}.
For each of seven education levels $k$ provided in the township population for 2020, we relate the number of residents $S_{rk}$ to the population of area $r$ by fitting
\begin{equation}
    \ln S_{rk}=\alpha_k+\beta_k\ln P_r+\varepsilon_{rk}.
    \label{eq:skill}
\end{equation}
The elasticity $\beta_k$ gives the percentage difference in group size associated with a 1\% difference in population.
Strictly increasing elasticities across education levels indicate that the boundaries capture skill sorting across labor markets.

\paragraph{Industrial location dissimilarity index.}
We compare the county shares of industrial firms and metropolitan land using the dissimilarity index~\cite{duncan-duncan:dissimilarity}
\begin{equation}
    D=\frac{1}{2}\sum_c
    \left\lvert\frac{F_c}{\sum_h F_h}-\frac{B_c}{\sum_h B_h}\right\rvert.
    \label{eq:industrial-dissimilarity}
\end{equation}
In county $c$, $F_c$ counts firms above the official revenue threshold and $B_c$ denotes land area within metropolitan boundaries.
A lower $D$ means the footprint more closely matches the industrial concentration recorded in county statistics.

\paragraph{Secondary-sector employment gradient.}
Job density typically falls with distance from the nearest employment center~\cite{mcmillen:chicago-subcenters}.
We compute the Spearman rank correlation across counties $c$
\begin{equation}
    \rho_E=\operatorname{Spearman}_{c}\!\left(d_c,E_c/A_c\right).
    \label{eq:employment-gradient}
\end{equation}
Here $d_c$ measures straight-line distance from the county centroid to the nearest metropolitan center, and $E_c/A_c$ is employment in industry and construction per unit of land.
A stronger negative correlation shows that the inferred centers align more closely with observed job concentrations.

\begin{figure*}[t]
\vspace{-0.8em}
    \centering
    \includegraphics[width=0.24\textwidth]{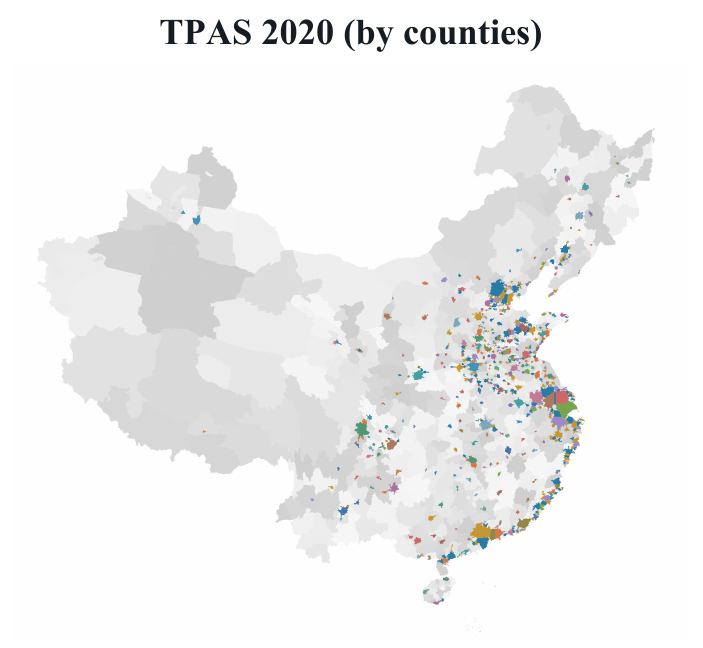}%
    \includegraphics[width=0.24\textwidth]{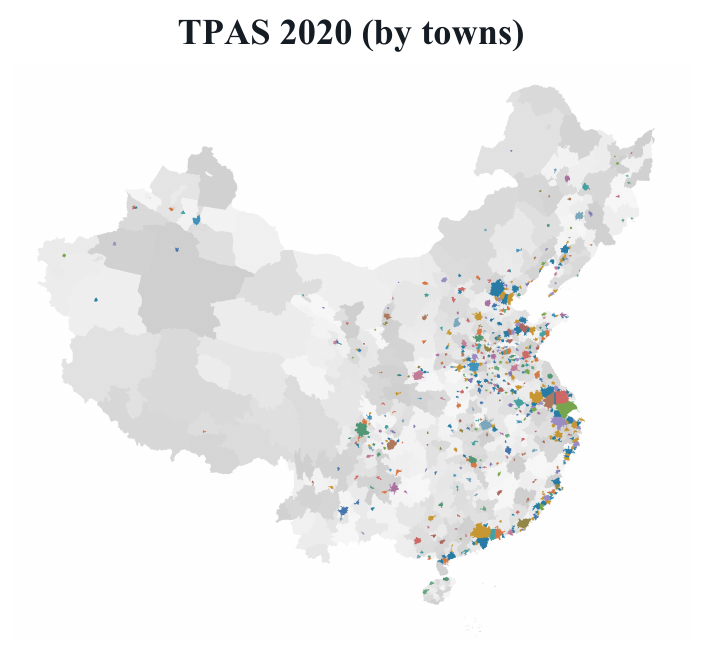}%
    \includegraphics[width=0.24\textwidth]{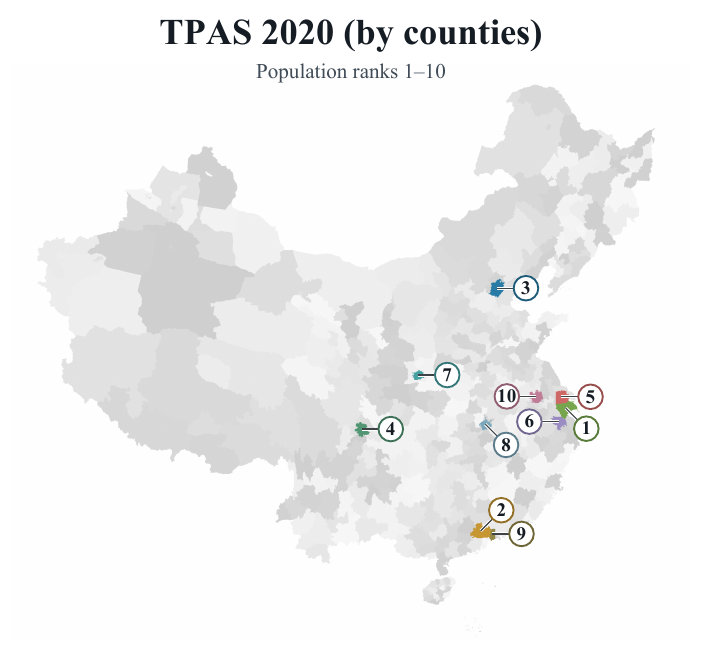}%
    \includegraphics[width=0.24\textwidth]{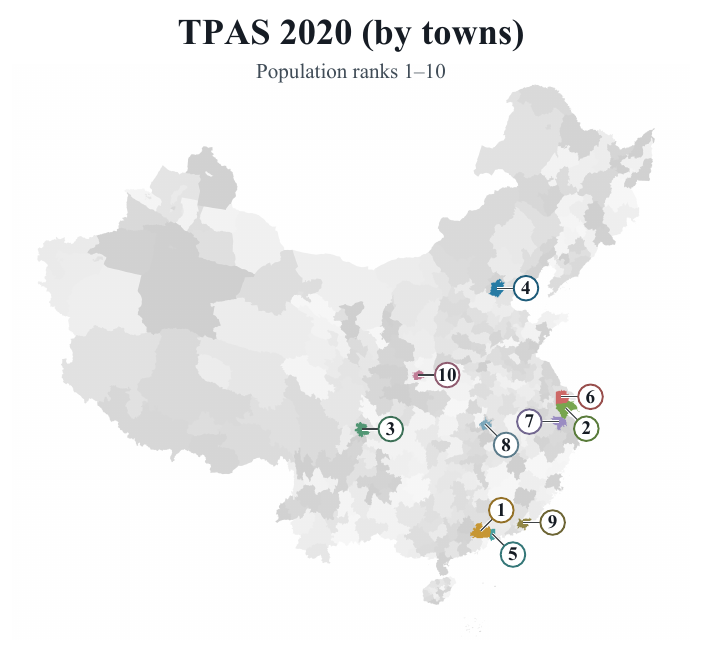}%
    \vspace{-0.4em}
    \caption{TPAS delineations in 2020. The first pair shows all 500 metropolitan areas, and the second pair highlights the top ten areas ranked by population. Each pair uses county (left) and township (right) population counts, respectively.}
    \label{fig:tpas_2020}
\vspace{-0.4em}
\end{figure*}

\begin{figure*}[t]
\vspace{-0.4em}
    \centering
    \includegraphics[width=0.9\textwidth]{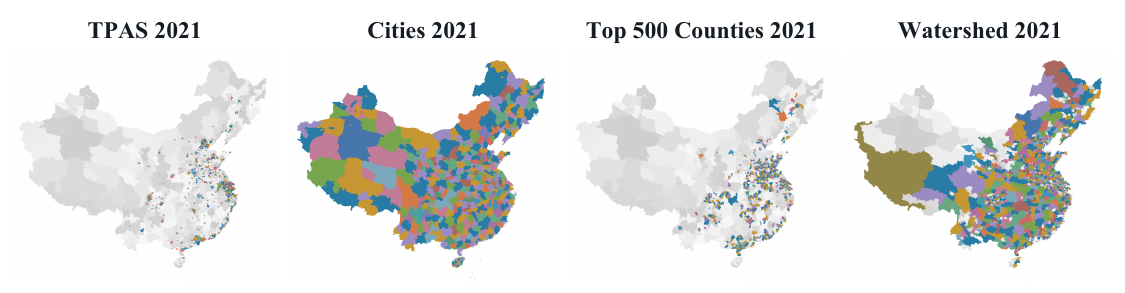}%
    \vspace{-0.4em}
    \caption{Metropolitan areas in 2021 under TPAS, Cities, Top 500 Counties, and Watershed. Colors distinguish neighboring regions.}
    \label{all_regions_comparison_1_2021}
\vspace{-0.4em}
\end{figure*}

\paragraph{Density gradient theory.}
Population density declines approximately exponentially with distance from the city center~\cite{clark:urban-population-densities}.
At each kilometer from 0 to 20\,km, we average local densities across centers and the four cardinal directions.
For the mean $\bar n(d)$ at distance $d$, we fit
\begin{equation}
    \ln \bar n(d)=\alpha_D+\gamma d+\varepsilon_d.
    \label{eq:density-gradient}
\end{equation}
A negative slope and high $R^2$ show that the inferred centers capture the expected decline in residential density.

\paragraph{Urban scaling laws.}
Across cities, economic output typically increases faster than population, while the shared public infrastructure more slowly~\cite{bettencourt-et-al:urban-scaling}.
For each indicator $Y_{rj}$ in area $r$, we fit
\begin{equation}
    \ln Y_{rj}=\alpha_j+\eta_j\ln P_r+\varepsilon_{rj}.
    \label{eq:urban-scaling}
\end{equation}
We expect superlinear scaling ($\hat\eta_j>1$) for GDP and value added in the secondary and tertiary sectors, and sublinear scaling ($\hat\eta_j<1$) for counts of primary/secondary schools, beds in hospitals and health centers, and subdistrict offices.
When all seven conditions hold, boundaries capture higher output per resident and economies of scale in public services.

\subsection{Comparison Experiments}
\label{subsec:comparison-experiments}

\paragraph{Baselines.}
We compare TPAS with nine baselines.
Cities and Top 500 Counties test how well city jurisdictions and the most populous counties approximate metropolitan areas.
Watershed segments annual mean radiance directly, testing the value of learned features.
Convolutional Autoencoder (CAE)~\cite{masci-et-al:cae} and ViT Autoencoder~\cite{dosovitskiy-et-al:vit} stack months as channels, testing whether convolutional or transformer models can recover persistent activity through reconstruction alone.
Single-Scene~\cite{saha-et-al:single-scene} tests whether agreement across image perturbations can substitute for agreement across months.
We compare whole-month prediction with spatiotemporal masking in SatSwinMAE~\cite{nakayama-et-al:satswinmae}, multiscale reconstruction in \mbox{SatMAE++}~\cite{noman-et-al:satmae-pp}, and selective patch prediction in SelectiveMAE~\cite{wang-et-al:selectivemae}.
Similar to TPAS, all six deep learning-based baselines employ clustering and watershed segmentation to delineate regions.

\paragraph{Metropolitan delineation performance.}
Figure~\ref{fig:tpas_2020} shows the areas derived by TPAS in 2020. Most TPAS footprints lie in eastern China, with dense clusters along the economically developed coast.
These clusters trace the urban corridors of North China, the Yangtze River Delta, and the Pearl River Delta, three of China's major economic regions.
County and township population counts yield similar footprints even where ranks among the ten most populous areas change.

Figure~\ref{all_regions_comparison_1_2021} illustrates two ways administrative boundaries can obscure economic activity.
The Cities baseline includes extensive rural hinterlands, while Top 500 Counties can split a continuous urban area at county lines.
Watershed relies on mean brightness alone and extends far into sparsely lit land, especially in western China.
In contrast, TPAS resolves finer, more compact boundaries around persistent urban cores.

\begin{figure*}[t]
\vspace{-1.2em}
    \centering
    \includegraphics[width=0.65\textwidth]{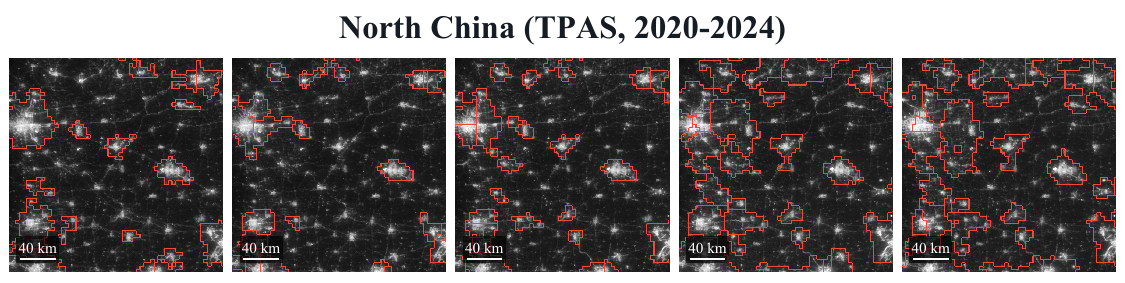}%
    \vspace{-0.4em}
    \caption{TPAS boundaries (red) over nighttime lights in North China, from 2020 to 2024 (left to right). Each panel shows the same area.}
    \label{north_china_tpas_2020-2024}
\vspace{-0.4em}
\end{figure*}

Figure~\ref{north_china_tpas_2020-2024} tracks metropolitan expansion around Shijiazhuang in North China.
The bright core on the left remains distinct as TPAS traces a wider footprint in 2023 and 2024, consistent with independent land-use evidence of new development on the urban fringe~\cite{xiong-yao:shijiazhuang}.

\begin{figure}[t]
\vspace{-0.4em}
    \centering
    \includegraphics[width=0.48\textwidth]{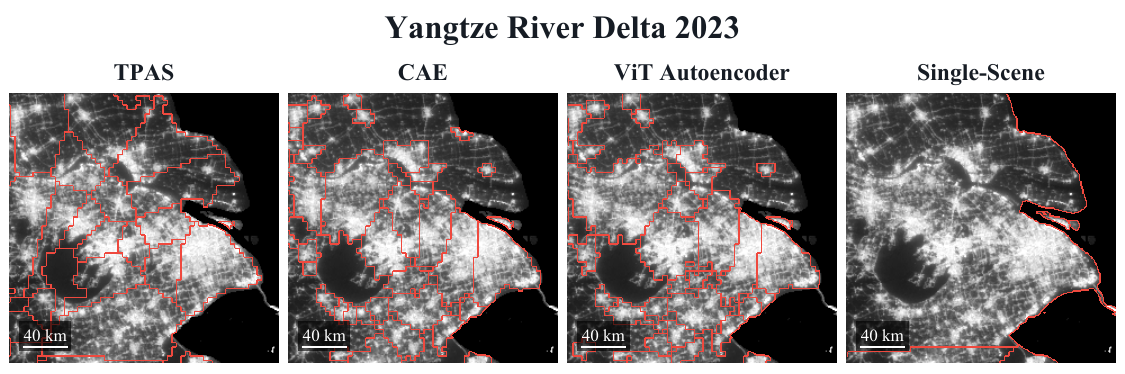}%
    \vspace{-0.4em}
    \caption{Metropolitan boundaries (red) in the Yangtze River Delta in 2023. Each method is shown over the same nighttime lights.}
    \label{yangtze_river_delta_comparison_2_2023}
\vspace{-0.8em}
\end{figure}

In the Yangtze River Delta (Figure~\ref{yangtze_river_delta_comparison_2_2023}), CAE and ViT Autoencoder isolate small patches north of the estuary and fragment the southern urban corridor, potentially splitting economically connected settlements.
Single-Scene groups most of the visible delta into one region.
TPAS links settlements along continuous corridors of light while separating distinct urban cores.
Appendix~\ref{sec:supplementary-delineation} provides more delineation maps.

\begin{table}[t]
\vspace{-0.4em}
    \centering
    \footnotesize
    \setlength{\tabcolsep}{2pt}
    \renewcommand{\arraystretch}{1.12}
    \begin{tabular*}{\columnwidth}{@{\extracolsep{\fill}}lrrrrcc@{}}
    \toprule
    Method & Zipf & $D\!\downarrow$ & $\rho_E\!\downarrow$ & $R^2\!\uparrow$ & Scale & Skill \\
    \midrule
    Cities           & \textminus{}0.681 & 0.725 & \textminus{}0.547 & 0.869 & No & No \\
    Top 500 Counties & \textminus{}3.236 & 0.698 & \textminus{}0.717 & \textbf{0.987} & No & No \\
    Watershed        & \textminus{}1.292 & 0.690 & \textminus{}0.658 & \underline{0.973} & No & No \\
    CAE              & \underline{\textminus{}0.979} & 0.446 & \textbf{\textminus{}0.767} & 0.935 & No & No \\
    ViT Autoencoder  & \textminus{}0.945 & 0.455 & \underline{\textminus{}0.762} & 0.939 & Yes & No \\
    Single-Scene     & \textminus{}0.950 & \underline{0.444} & \textminus{}0.435 & 0.964 & Yes & No \\
    SatSwinMAE       & \textminus{}0.858 & 0.450 & \textminus{}0.713 & 0.946 & Yes & No \\
    SatMAE++         & \textminus{}0.902 & 0.494 & \textminus{}0.718 & 0.954 & Yes & No \\
    SelectiveMAE     & \textminus{}0.973 & 0.450 & \textminus{}0.722 & 0.966 & Yes & No \\
    \midrule
    \textbf{TPAS}    & \textbf{\textminus{}1.002}\rlap{\textsuperscript{*}} & \textbf{0.420} & \textminus{}0.760 & 0.964 & Yes & \textbf{Yes} \\
    \bottomrule
    \end{tabular*}
    \vspace{-0.4em}
    \caption{Urban economic metrics in 2020 (for metropolitan areas with township population counts). A star marks $p>0.05$ for the Zipf test of $\beta=-1$. Scale and Skill indicate whether all seven scaling conditions and strictly increasing skill elasticities hold, respectively. Bold and underlining mark first and second place.}
    \label{tab:economy-2020}
\vspace{-0.4em}
\end{table}

\paragraph{Urban economic validation.}
In 2020, TPAS alone recovers strictly increasing population elasticities across all seven education levels (Table~\ref{tab:economy-2020}).
It also yields the Zipf slope closest to $-1$ and the lowest industrial dissimilarity ($0.420$ versus $0.444$ for Single-Scene).
TPAS thus captures the population hierarchy, skill sorting, and the geography of production.

TPAS ranks first in 15 of the 16 numerical comparisons for 2021--2024 (Table~\ref{tab:economy-2021-2024}).
Its centers yield the strongest negative employment gradient and the best fit to the population density gradient in all four years.
Its footprints also achieve the lowest industrial dissimilarity from 2022 through 2024.
TPAS is the only method that produces Zipf slopes statistically consistent with $-1$ in all five years.
Each estimate lies within $0.008$ of $-1$, and TPAS meets all seven scaling conditions every year.
Appendix~\ref{sec:complete-comparison} reports the full numerical results.
We also test the fixed 2020 boundaries against subsequent economic data for further validation (Appendix~\ref{sec:fixed_2020}).

\begin{table*}[t]
\vspace{-0.8em}
    \centering
    \small
    \setlength{\tabcolsep}{1.7pt}
    \renewcommand{\arraystretch}{1.18}
    \resizebox{\textwidth}{!}{%
    \begin{tabular}{@{}l@{\hspace{.8em}}r@{\hspace{.57em}}rrrc@{\hspace{.8em}}r@{\hspace{.57em}}rrrc@{\hspace{.8em}}r@{\hspace{.57em}}rrrc@{\hspace{.8em}}r@{\hspace{.57em}}rrrc@{}}
    \toprule
    & \multicolumn{5}{c}{\textbf{2021}} & \multicolumn{5}{c}{\textbf{2022}}
    & \multicolumn{5}{c}{\textbf{2023}} & \multicolumn{5}{c}{\textbf{2024}} \\
    \cmidrule(lr){2-6}\cmidrule(lr){7-11}\cmidrule(lr){12-16}\cmidrule(lr){17-21}
    Method
    & Zipf & $D\!\downarrow$ & $\rho_E\!\downarrow$ & $R^2\!\uparrow$ & Scale
    & Zipf & $D\!\downarrow$ & $\rho_E\!\downarrow$ & $R^2\!\uparrow$ & Scale
    & Zipf & $D\!\downarrow$ & $\rho_E\!\downarrow$ & $R^2\!\uparrow$ & Scale
    & Zipf & $D\!\downarrow$ & $\rho_E\!\downarrow$ & $R^2\!\uparrow$ & Scale \\
    \midrule
    Cities           & \textminus{}0.664 & 0.725 & \textminus{}0.542 & 0.924 & Yes &
                       \textminus{}0.667 & 0.724 & \textminus{}0.536 & 0.928 & Yes &
                       \textminus{}0.667 & 0.723 & \textminus{}0.528 & 0.907 & Yes &
                       \textminus{}0.665 & 0.722 & \textminus{}0.527 & 0.920 & Yes \\
    Top 500 Counties & \textminus{}3.671 & 0.710 & \textminus{}0.693 & 0.983 & No &
                       \textminus{}3.638 & 0.711 & \textminus{}0.691 & 0.984 & No &
                       \textminus{}3.616 & 0.710 & \textminus{}0.689 & 0.981 & No &
                       \textminus{}3.577 & 0.709 & \textminus{}0.686 & 0.984 & No \\
    Watershed        & \textminus{}1.317 & 0.687 & \textminus{}0.646 & 0.979 & No &
                       \textminus{}1.269 & 0.671 & \textminus{}0.618 & 0.976 & No &
                       \textminus{}1.219 & 0.682 & \textminus{}0.632 & 0.918 & No &
                       \textminus{}1.210 & 0.662 & \textminus{}0.610 & 0.951 & No \\
    CAE              & \textminus{}0.796 & 0.465 & \textminus{}0.749 & 0.970 & Yes &
                       \textminus{}0.702 & 0.467 & \textminus{}0.723 & 0.973 & No &
                       \textminus{}0.822 & 0.452 & \underline{\textminus{}0.760} & 0.960 & No &
                       \textminus{}0.852 & 0.459 & \underline{\textminus{}0.753} & 0.976 & No \\
    ViT Autoencoder  & \textminus{}0.813 & 0.457 & \underline{\textminus{}0.758} & 0.973 & Yes &
                       \textminus{}0.791 & 0.456 & \underline{\textminus{}0.749} & 0.990 & Yes &
                       \textminus{}0.828 & 0.468 & \textminus{}0.756 & 0.978 & Yes &
                       \textminus{}0.813 & 0.465 & \textminus{}0.752 & 0.977 & Yes \\
    Single-Scene     & \textminus{}0.873 & \textbf{0.442} & \textminus{}0.461 & 0.956 & Yes &
                       \textminus{}0.632 & 0.616 & \textminus{}0.176 & 0.974 & No &
                       \textminus{}0.760 & 0.466 & \textminus{}0.153 & 0.840 & Yes &
                       \underline{\textminus{}0.864} & \underline{0.424} & \textminus{}0.458 & 0.982 & Yes \\
    SatSwinMAE       & \underline{\textminus{}0.886} & 0.470 & \textminus{}0.751 & 0.983 & No &
                       \textminus{}0.397 & 0.507 & \textminus{}0.632 & 0.978 & No &
                       \underline{\textminus{}0.904} & 0.469 & \textminus{}0.743 & \underline{0.987} & Yes &
                       \textminus{}0.603 & 0.469 & \textminus{}0.647 & 0.970 & Yes \\
    SatMAE++         & \textminus{}0.725 & 0.506 & \textminus{}0.715 & \underline{0.986} & Yes &
                       \textminus{}0.743 & 0.497 & \textminus{}0.715 & 0.974 & No &
                       \textminus{}0.840 & 0.492 & \textminus{}0.737 & 0.981 & No &
                       \textminus{}0.764 & 0.502 & \textminus{}0.712 & \underline{0.992} & Yes \\
    SelectiveMAE     & \textminus{}0.797 & \underline{0.443} & \textminus{}0.658 & 0.986 & Yes &
                       \underline{\textminus{}0.854} & \underline{0.448} & \textminus{}0.718 & \underline{0.993} & No &
                       \textminus{}0.890 & \underline{0.434} & \textminus{}0.706 & 0.953 & Yes &
                       \textminus{}0.816 & 0.428 & \textminus{}0.588 & 0.971 & No \\
    \midrule
    \textbf{TPAS}    & \textbf{\textminus{}0.996}\rlap{\textsuperscript{*}} & 0.451 & \textbf{\textminus{}0.762} & \textbf{0.992} & Yes &
                       \textbf{\textminus{}1.007}\rlap{\textsuperscript{*}} & \textbf{0.429} & \textbf{\textminus{}0.778} & \textbf{0.993} & Yes &
                       \textbf{\textminus{}1.003}\rlap{\textsuperscript{*}} & \textbf{0.419} & \textbf{\textminus{}0.761} & \textbf{0.988} & Yes &
                       \textbf{\textminus{}0.997}\rlap{\textsuperscript{*}} & \textbf{0.416} & \textbf{\textminus{}0.772} & \textbf{0.993} & Yes \\
    \bottomrule
    \end{tabular}}
    \vspace{-0.4em}
    \caption{Urban economic metrics for 2021--2024. A star marks $p>0.05$ for the Zipf test of $\beta=-1$. Scale indicates whether all seven scaling conditions holds. Bold and underlining mark first and second place within each year, ranked before rounding.}
    \label{tab:economy-2021-2024}
\vspace{-0.4em}
\end{table*}

\paragraph{Learning from nighttime lights.}
To test whether better representations of nighttime activity help explain the gains on economic validation, we evaluate three metrics on 62 geographically held-out tiles.
We predict even months from odd months and vice versa.
\emph{Hidden-month MSE} averages squared pixelwise brightness errors to measure how well each model recovers recurring activity.
\emph{Spatial gradient MSE} compares horizontal and vertical gradients of predicted and observed mean brightness over hidden months, penalizing misplaced edges and blurred gaps between cores.
\emph{Frozen probe NMSE} measures how accurately a linear probe predicts mean brightness and both gradients for hidden months from frozen features, testing what the encoder retains without the decoder.

\begin{table}[t]
\vspace{-0.4em}
    \centering
    \footnotesize
    \setlength{\tabcolsep}{1.6pt}
    \renewcommand{\arraystretch}{1.12}
    \begin{tabular*}{\columnwidth}{@{\extracolsep{\fill}}lccc@{\hspace{1em}}ccc@{}}
    \toprule
    & \multicolumn{3}{c}{\textbf{2020}} & \multicolumn{3}{c}{\textbf{2021}} \\
    \cmidrule(lr){2-4}\cmidrule(lr){5-7}
    Method & Month & Gradient & Probe & Month & Gradient & Probe \\
    \midrule
    CAE              & 0.143 & \underline{0.049} & \underline{0.413} & 0.160 & 0.059 & \underline{0.414} \\
    ViT Autoencoder  & \underline{0.133} & 0.051 & 0.470 & \underline{0.140} & \underline{0.058} & 0.477 \\
    Single-Scene     & 0.220 & 0.175 & 0.430 & 0.203 & 0.187 & 0.434 \\
    SatSwinMAE       & 0.648 & 0.797 & 0.477 & 0.758 & 0.805 & 0.476 \\
    SatMAE++         & 2.018 & 0.808 & 0.521 & 0.942 & 0.838 & 0.509 \\
    SelectiveMAE     & 0.554 & 0.908 & 0.511 & 0.592 & 0.955 & 0.505 \\
    \midrule
    \textbf{TPAS}    & \textbf{0.117} & \textbf{0.030} & \textbf{0.383} & \textbf{0.132} & \textbf{0.039} & \textbf{0.386} \\
    \bottomrule
    \end{tabular*}
    \vspace{-0.4em}
    \caption{Geographic holdout errors for 2020 and 2021. Columns report hidden-month MSE ($\times 10^{-2}$), spatial gradient MSE ($\times 10^{-3}$), and frozen probe NMSE for each year. Bold and underlining mark the lowest and second-lowest errors in each column.}
    \label{tab:geographic-holdout}
\vspace{-0.4em}
\end{table}

\begin{figure}[t]
\vspace{-0.4em}
    \centering
    \includegraphics[width=0.23\textwidth]{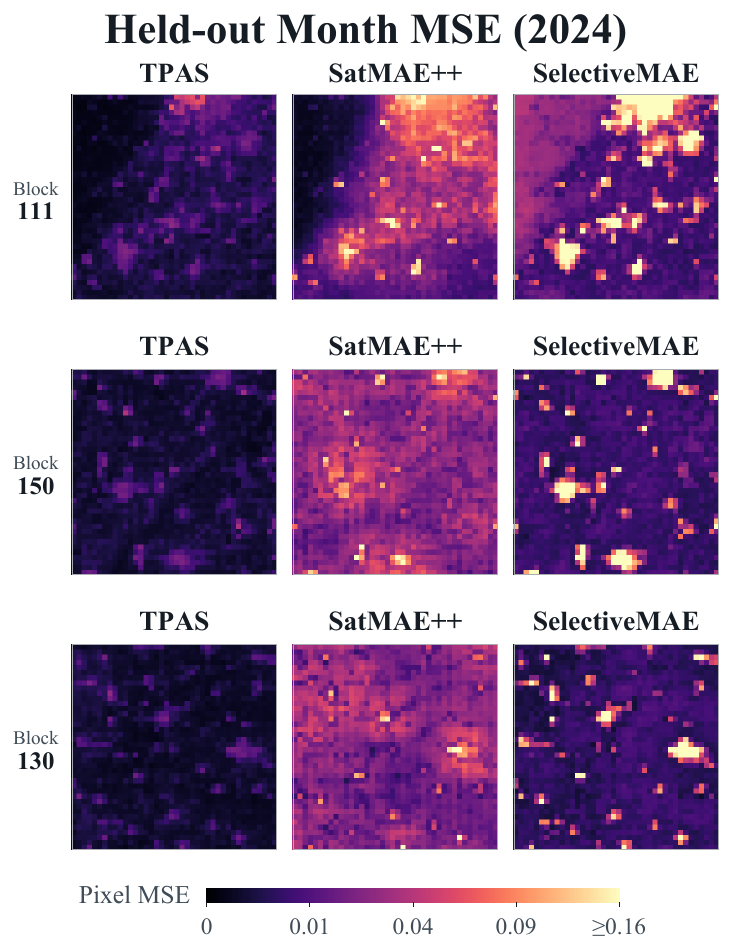}%
    \hspace{0em}
    \includegraphics[width=0.23\textwidth]{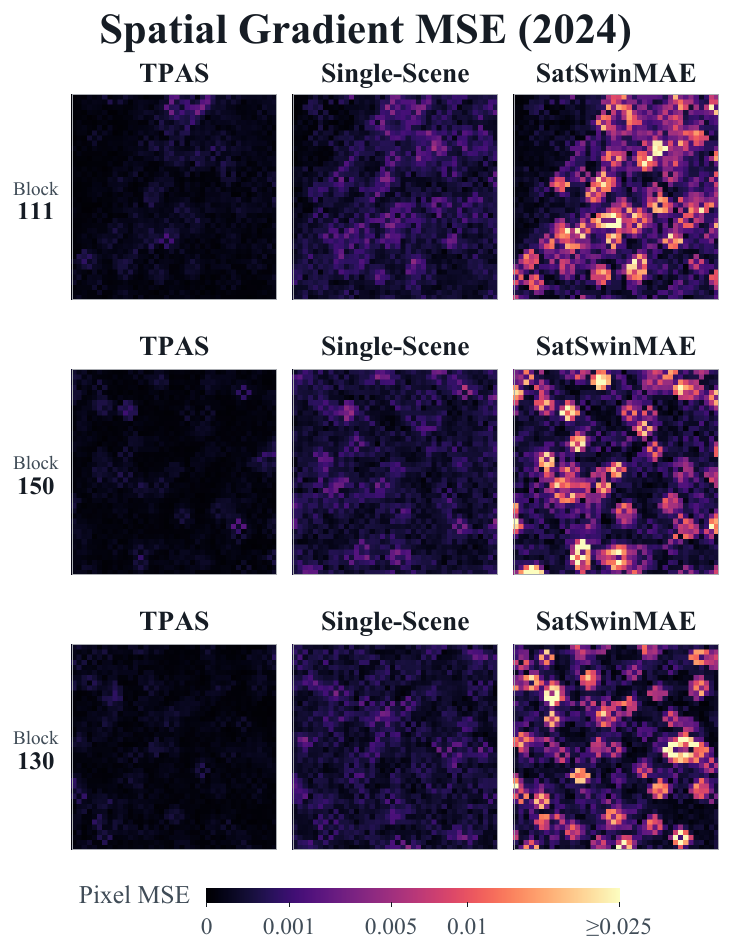}%
    \vspace{-0.4em}
    \caption{Pixelwise errors on three held-out tiles in 2024. The left panel shows hidden-month MSE and the right shows spatial gradient MSE. Brighter colors indicate larger errors within each panel.}
    \label{learning-comparison}
\vspace{-0.8em}
\end{figure}

TPAS achieves the lowest error on all three metrics in both years (Table~\ref{tab:geographic-holdout}).
Its largest gains are in spatial gradient MSE, with reductions of 37.6\% in 2020 and 33.3\% in 2021 relative to the best baseline in each year.
Across the three 2024 tiles in Figure~\ref{learning-comparison}, TPAS reduces both the broad patches of brightness error seen with \mbox{SatMAE++} and the sharp bands of gradient error seen with SatSwinMAE.
These gains help preserve the local contrast that separates adjacent cores.
Appendix~\ref{sec:complete-comparison} also reports the complete learning comparison results.

\subsection{Ablation Studies}
\label{subsec:ablation-studies}

To test cross-month prediction, we restrict reconstruction to visible months while retaining consensus (\emph{No Hidden-Month Loss}).
To test feature alignment across views, we retain full-year prediction and remove the consensus loss (\emph{No Spatial Consensus}).
We remove both mechanisms from the autoencoder (\emph{Visible-Only AE}) to assess their joint contribution.

\begin{table}[t]
\vspace{-0.4em}
    \centering
    \footnotesize
    \setlength{\tabcolsep}{1.8pt}
    \renewcommand{\arraystretch}{1.18}
    \resizebox{\columnwidth}{!}{%
    \begin{tabular}{@{}lr@{\hspace{0.7em}}rr@{\hspace{0.8em}}ccc@{}}
    \toprule
    & \multicolumn{3}{c}{\textbf{Economic metrics}} & \multicolumn{3}{c}{\textbf{Geographic holdout}} \\
    \cmidrule(lr){2-4}\cmidrule(lr){5-7}
    Variant & Zipf & $D\!\downarrow$ & $R^2\!\uparrow$ & Month & Gradient & Probe \\
    \midrule
    No Hidden-Month Loss & \underline{\textminus{}1.017} & 0.427 & 0.954 & 0.129 & 0.033 & \underline{0.399} \\
    No Spatial Consensus & \textminus{}1.035 & \underline{0.427} & \underline{0.955} & \textbf{0.108} & \underline{0.031} & 0.403 \\
    Visible-Only AE      & \textminus{}1.030 & 0.429 & 0.944 & 0.137 & 0.034 & 0.425 \\
    \midrule
    \textbf{TPAS}        & \textbf{\textminus{}1.002}\rlap{\textsuperscript{*}} & \textbf{0.420} & \textbf{0.964} & \underline{0.117} & \textbf{0.030} & \textbf{0.383} \\
    \bottomrule
    \end{tabular}}
    \vspace{-0.4em}
    \caption{TPAS ablation results in 2020. Month and Gradient report MSE in units of $10^{-2}$ and $10^{-3}$, respectively. Probe reports NMSE. A star marks $p>0.05$ for the Zipf test of $\beta=-1$. Bold and underlining mark first and second place before rounding.}
    \label{tab:ablation-2020}
\vspace{-0.8em}
\end{table}

With consensus in place, adding cross-month prediction reduces hidden-month MSE by 9.4\% and spatial gradient MSE by 7.8\% (Table~\ref{tab:ablation-2020}).
Predicting unseen months thus helps recover recurring light patterns and the transitions that mark urban edges.
Restoring consensus reduces frozen probe NMSE by 5.1\%.
The probe thus recovers brightness and its gradients more accurately from the features used for clustering.

TPAS leads on all the three economic metrics listed in Table~\ref{tab:ablation-2020}.
Adding consensus shifts the Zipf slope from $-1.035$ to $-1.002$, the only estimate statistically consistent with $-1$.
Compared with \emph{Visible-Only AE}, TPAS better captures industrial concentration and the population density gradient.
Appendix~\ref{sec:complete-ablation} further reports the complete ablation results.

\section{Societal Applications with TPAS}
\label{sec:tpas-applications}

\paragraph{Case study in cross-city governance.}
TPAS traces persistent activity across city limits, showing where neighboring cities could plan transit together.
We can design to link two cities if each accounts for at least 10\% of the estimated population of the same TPAS metropolitan area.
From 2020 to 2024, such areas accounted for 26.8\%--36.0\% of the combined population of the 500 metropolitan areas each year.
Nationwide, 40 city pairs met this criterion in all five years.

\begin{figure}[t]
\vspace{-0.4em}
    \centering
    \includegraphics[width=\columnwidth]{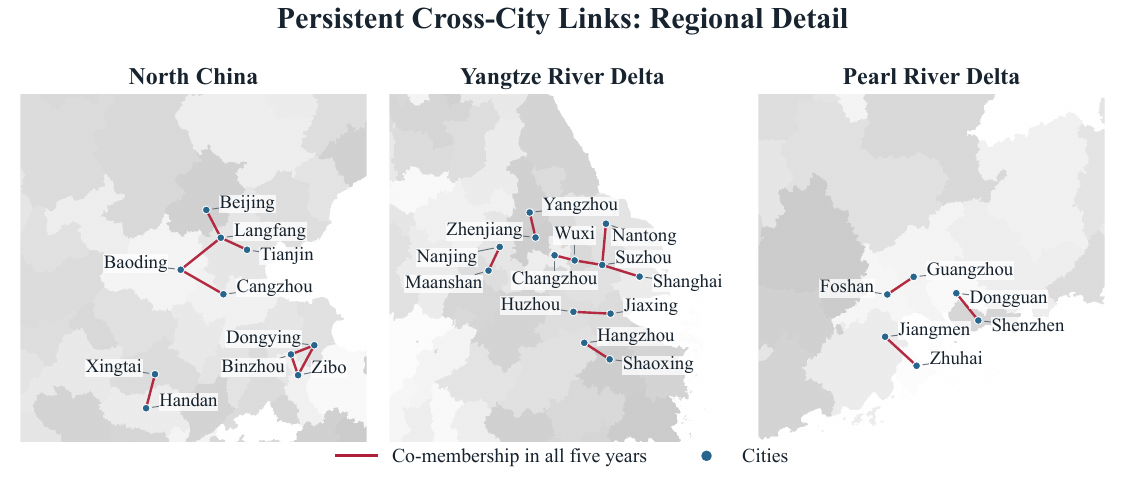}
    \vspace{-1.6em}
    \caption{Persistent links (red) include Beijing--Langfang (left), Shanghai--Suzhou (center), and Guangzhou--Foshan (right).}
    \label{persistent_city_links_regional_detail_2020-2024}
\vspace{-0.8em}
\end{figure}

Figure~\ref{persistent_city_links_regional_detail_2020-2024} highlights Shanghai, Wuxi, and Nantong as potential partners for Suzhou.
TPAS pairs Suzhou with Shanghai in 2020, three years before their metro systems connected at Huaqiao~\cite{suzhou:metro-link}. Transit agencies can overlay bus routes on each shared footprint to find communities without service to nearby rail stations.
Each city's share of the area's population can guide how the agencies divide the cost of extending service. Appendix~\ref{sec:societal-applications} shows more cases about how TPAS can guide healthcare resource allocation and the siting of emergency supply centers.

\section{Conclusion}
\label{sec:conclusion}

TPAS delineates metropolitan areas from recurring patterns in monthly nighttime lights without requiring commuting records or annotated boundaries.
Our ablations show that cross-month prediction improves the recovery of urban edges, while spatial consensus preserves local contrast in the features used for segmentation.
In mainland China, the resulting boundaries capture how economic output and public services scale with population, and the inferred centers reflect where jobs and residents concentrate.
These maps can help local governments coordinate transit across cities, allocate healthcare resources, and select sites for emergency supply centers.

\clearpage

\section*{Use of AI}
AI tools were used for preliminary research exploration and writing polishing. The authors led all core aspects of this research. All AI-assisted content was reviewed by the authors.

\bibliographystyle{named}
\bibliography{ijcai27}

\clearpage

\appendix
\begingroup
\finalhyphendemerits=100000

\section{TPAS Implementation and Hyperparameter Settings}
\label{sec:tpas-details}

\subsection{TPAS Implementation}
\label{sec:tpas-implementation}

\paragraph{Monthly inputs.}
Each 4~km working pixel covers a $4\times4$ block of the 1~km VIIRS grid.
For month $m$ and block $i$, we set negative radiances to zero and average the valid pixels to obtain $L_{mi}$.
For every block with at least one valid pixel, we compute $x_{mi}=\ln(1+L_{mi})/4$.

\paragraph{Geographic split and sampling.}
We retain nonoverlapping tiles with at least 30\% valid coverage.
A hash of each tile's starting row and column determines its fold.
We use the fraction of valid pixels to weight training tiles for sampling with replacement.
We rotate and flip all months and the mask together.

\paragraph{Complementary views.}
At each update, we randomly split each tile's months into $V$ and $\bar V$.
In view $S$, the shared encoder $\phi$ processes each visible month's brightness and its absolute deviation from that pixel's visible-month mean.
We average the outputs to obtain $u_i^S$.
A spatial convolution, two residual blocks, and a pointwise projection yield $z_i^S$.
Each block normalizes its convolution output across channels at each pixel, adds the block input, and applies SiLU.
A shared decoder predicts all months from $z_i^S$, which covers a $36\times36$~km neighborhood.

\paragraph{Training and model selection.}
A valid pixel's weight $w_{mi}^S$ is 5 above the 70th percentile of annual mean brightness and 1 otherwise, doubled to 10 and 2 in hidden months.
We divide each view's weighted sum of squared errors by its total valid weight.
To align recurring edges across views, the consensus loss averages squared feature differences over channels and valid pixels.
After each epoch, we predict even months from odd months and vice versa on validation tiles disjoint from the 62 test tiles.
We select the checkpoint minimizing MSE pooled over valid hidden-month observations in both views.

\paragraph{Active footprint.}
We encode all months together, reading a margin around each tile and keeping only the central outputs.
We estimate channel means and standard deviations from a sample of valid pixels and fit a Gaussian mixture to the standardized sample.
Using the same statistics nationwide, we assign each valid pixel to its most probable component.
Each pixel's score is its mean reconstructed brightness over the year, clipped below at zero.
The cluster with the higher mean score defines the footprint.

\paragraph{Regional boundaries.}
Within the footprint, we measure Euclidean distance to the nearest exterior pixel.
We visit distance peaks from highest to lowest, suppressing peaks too close to a selected seed.
Separation is the larger of the absolute row and column offsets.
If fewer than 1,000 seeds remain, we reduce the spacing by one working pixel and repeat.
A watershed on the negative distance map separates neighboring cores.
Components without seeds remain background.

\paragraph{Centers and population.}
We copy each label to its $4\times4$ block, crop to the original extent, and reapply the mask.
We weight each region's pixel coordinates by annual mean raw radiance and round the center to the nearest 1~km pixel.
Each~administrative unit contributes a share of its population equal to the fraction of its area within the region.
We retain the 500 most populous regions and preserve their original labels.

\subsection{Hyperparameter Settings}
\label{sec:hyperparameter-settings}

Table~\ref{tab:tpas-hyperparameters} lists the default hyperparameters for TPAS.

\begin{table}[!ht]
    \centering
    \small
    \setlength{\tabcolsep}{2pt}
    \renewcommand{\arraystretch}{1.23}
    \begin{tabular*}{\columnwidth}{@{\extracolsep{\fill}}ll@{}}
    \toprule
    Parameter & Default setting \\
    \midrule
    \multicolumn{2}{@{}l}{\textbf{Inputs and tile sampling}} \\
    Monthly images & 12 (January--December) \\
    Grid aggregation & $4\times4$ mean of valid pixels \\
    Brightness transform & $\ln(1+L_{mi})/4$ \\
    Tile size and coverage & $48\times48$, at least 30\% valid \\
    Geographic split & SHA-256, fold 0 of 5 held out \\
    Tile sampling weight & \makebox[143.44978pt][l]{Fraction of valid pixels in the tile} \\
    Random rotation & Uniform over $0^\circ$, $90^\circ$, $180^\circ$, $270^\circ$ \\
    Horizontal flip & Probability $0.5$ \\
    \midrule
    \multicolumn{2}{@{}l}{\textbf{Shared network}} \\
    Monthly encoder & $1\times1$, $2\to12\to12$, SiLU per layer \\
    Spatial input layer & $3\times3$, $12\to24$, SiLU \\
    Residual blocks & One $3\times3$ per block, dilations 1 and 2 \\
    Channel normalization & LayerNorm, $\epsilon=10^{-5}$ \\
    Feature projection & $1\times1$, $24\to8$ \\
    Decoder & $1\times1$, $8\to24\to12$, SiLU then linear \\
    Spatial resolution & Stride 1, $9\times9$ receptive field \\
    Trainable parameters & 14,036 \\
    \midrule
    \multicolumn{2}{@{}l}{\textbf{Training and model selection}} \\
    Visible months & 6 per view, equal weights \\
    Month weights & 2 hidden, 1 visible \\
    Joint loss weights & $0.5$ per view, $\lambda=0.1$ for consensus \\
    Batch size & 12 tiles \\
    Training schedule & 24 epochs of 45 updates (1,080 total) \\
    Optimizer & AdamW, fixed learning rate $10^{-3}$ \\
    Weight decay & $10^{-4}$ \\
    AdamW coefficients & $(\beta_1,\beta_2)=(0.9,0.999)$, $\epsilon=10^{-8}$ \\
    Gradient clipping & Global $\ell_2$ norm at most 5 \\
    Checkpoint selection & Lowest hidden-month MSE (odd/even) \\
    \midrule
    \multicolumn{2}{@{}l}{\textbf{Inference and delineation}} \\
    Output tile and margin & $128\times128$, 12 per side, zero padding \\
    Clustering sample & Up to 100,000, without replacement \\
    Minimum std. dev. & $10^{-6}$ per channel \\
    Gaussian mixture & 2 components, diagonal covariance \\
    Initialization & $k$-means, one run \\
    EM fitting & Up to 200 iterations, tolerance $10^{-3}$ \\
    Watershed seeds & 1,000, edge peaks allowed \\
    Initial seed spacing & 8~km (2 pixels), Chebyshev distance \\
    Watershed & 4 neighbors, compactness 0 \\
    Population ranking & 500 most populous regions \\
    \bottomrule
    \end{tabular*}
    \caption{Default TPAS settings. Tile sizes and margins are in 4~km pixels. Arrows show channel counts from input to output.}
    \label{tab:tpas-hyperparameters}
\end{table}

\twocolumn[{%
\section{Supplementary Experimental Results}
\label{sec:experiment-details}

\subsection{Supplementary Delineation Performance}
\label{sec:supplementary-delineation}

\begin{minipage}{\textwidth}
    \captionsetup{type=figure}
    \centering
    \includegraphics[width=\textwidth]{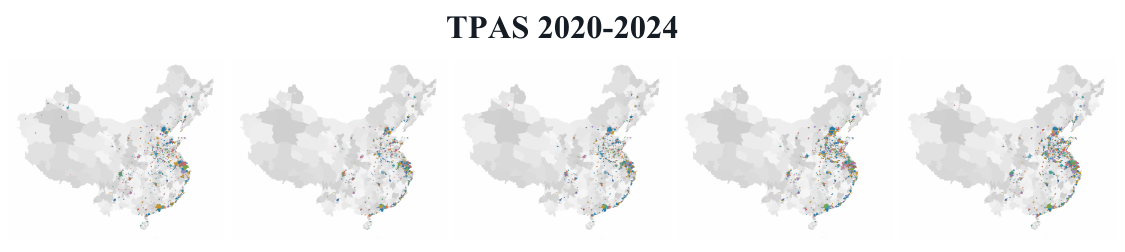}%
    \par\medskip
    \includegraphics[width=\textwidth]{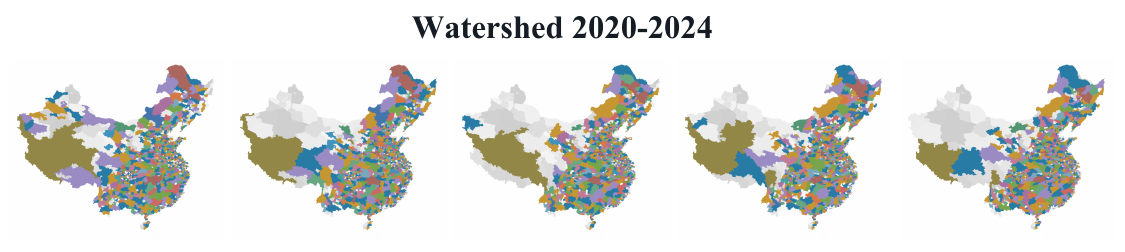}%
    \caption{TPAS (top) and Watershed (bottom). Each row runs from 2020 to 2024, left to right. Colors distinguish metropolitan areas within each map. Gray areas fall outside the selected regions.}
    \label{all_regions_tpas_2020-2024}
    \label{all_regions_watershed_2020-2024}
\end{minipage}\par\medskip

\begin{minipage}{\textwidth}
    \captionsetup{type=figure}
    \centering
    \includegraphics[width=\textwidth]{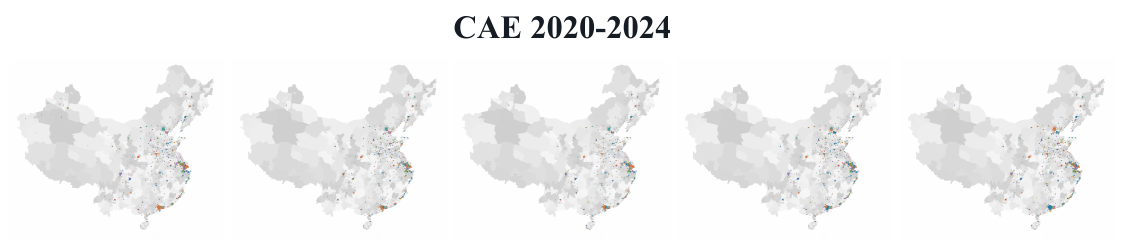}%
    \par\medskip
    \includegraphics[width=\textwidth]{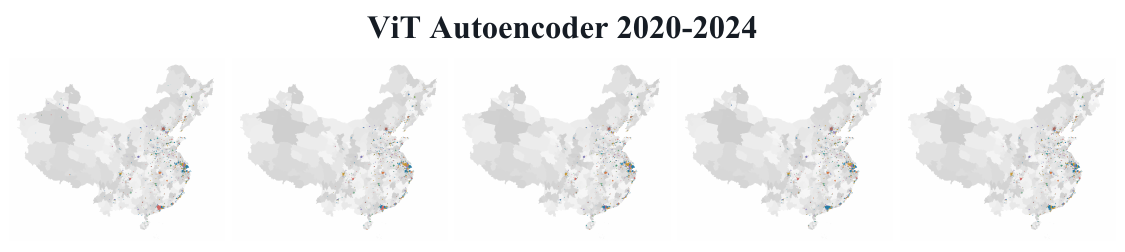}%
    \caption{CAE (top) and ViT Autoencoder (bottom) from 2020 to 2024. Both models stack the monthly images as channels.}
    \label{all_regions_cae_2020-2024}
    \label{all_regions_vit_autoencoder_2020-2024}
\end{minipage}\par\bigskip
}]

\paragraph{National patterns.}
Figure~\ref{all_regions_tpas_2020-2024} shows a persistent concentration of TPAS regions along the eastern seaboard and around inland cores.
Watershed extends large regions across sparsely lit western China.
TPAS confines the watershed to the footprint of recurring activity.

\begin{figure*}[!t]
    \centering
    \includegraphics[width=\textwidth]{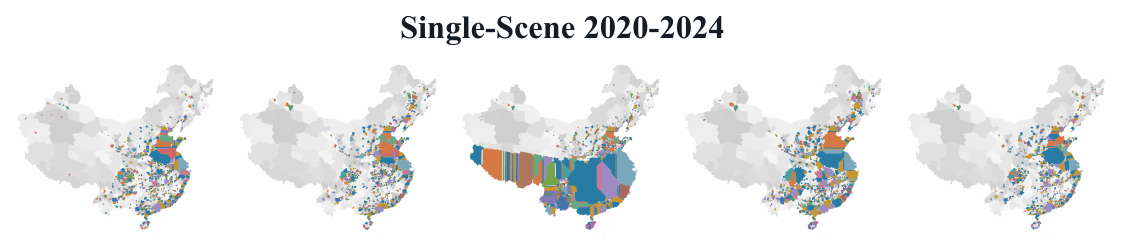}%
    \par\medskip
    \includegraphics[width=\textwidth]{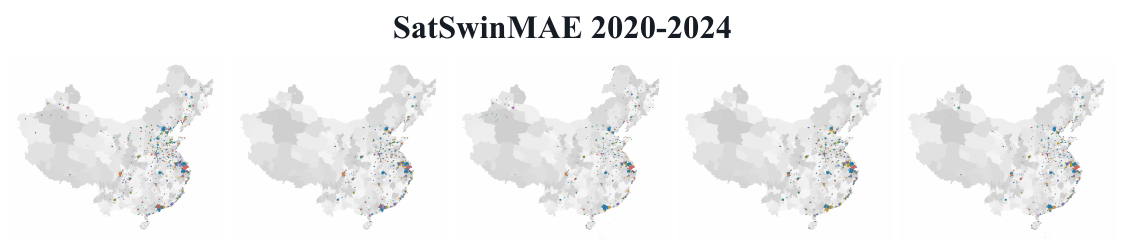}%
    \caption{Single-Scene (top) and SatSwinMAE (bottom) from 2020 to 2024. The middle panel in each row shows 2022.}
    \label{all_regions_single_scene_2020-2024}
    \label{all_regions_satswinmae_2020-2024}
\end{figure*}

\begin{figure*}[!t]
    \centering
    \includegraphics[width=\textwidth]{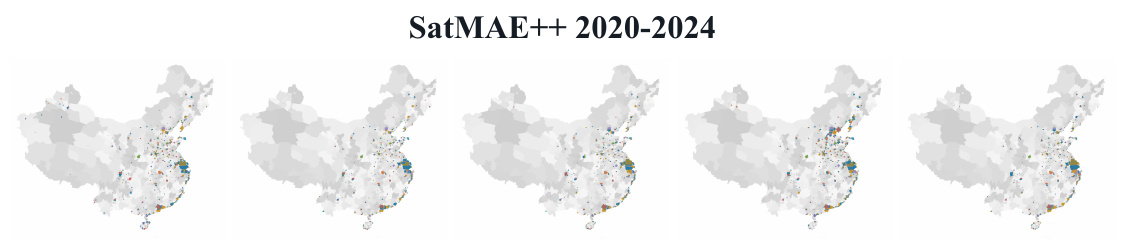}%
    \par\medskip
    \includegraphics[width=\textwidth]{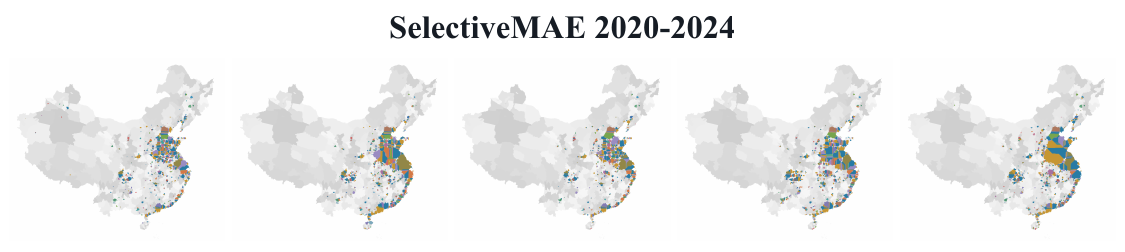}%
    \caption{SatMAE++ (top) and SelectiveMAE (bottom) from 2020 to 2024. The same map extent highlights differences in coverage across northern and eastern China.}
    \label{all_regions_satmaepp_2020-2024}
    \label{all_regions_selectivemae_2020-2024}
\end{figure*}

\newpage
The CAE and ViT Autoencoder maps in Figure~\ref{all_regions_cae_2020-2024} show smaller patches along the coast.
TPAS traces wider clusters around these centers while retaining gaps between them.
These gaps help distinguish nearby metropolitan areas in densely settled regions.
\newpage

\paragraph{Consistency across years.}
The Single-Scene map for 2022 in Figure~\ref{all_regions_single_scene_2020-2024} contains a broad band with a nearly straight northern edge across southern China.
In the same year, TPAS retains the eastern clusters visible in the preceding and following years.
SatSwinMAE also recovers the broad east--west contrast, with smaller footprints in the east.

\begin{figure*}[!t]
    \centering
    \includegraphics[width=\textwidth]{figs/north_china_tpas_2020-2024.pdf}%
    \par\medskip
    \includegraphics[width=\textwidth]{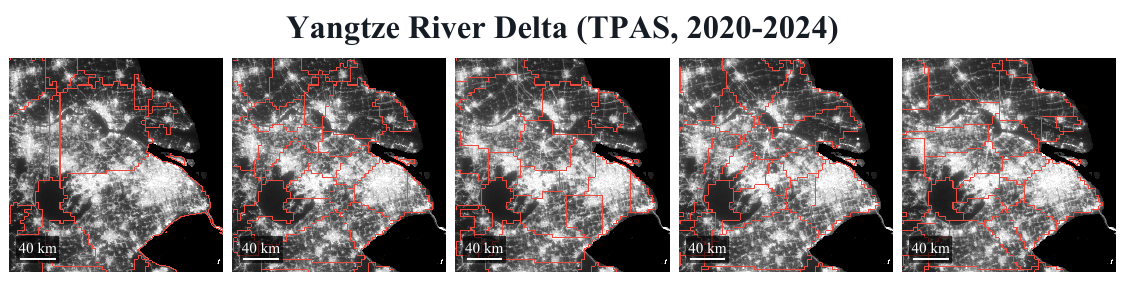}%
    \par\medskip
    \includegraphics[width=\textwidth]{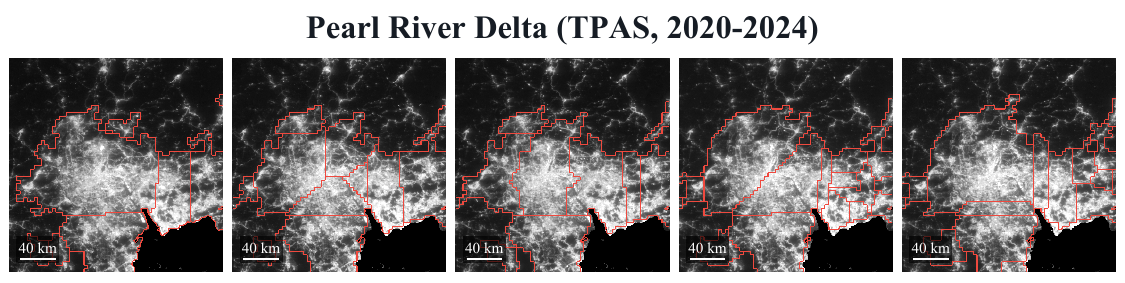}%
    \caption{TPAS boundaries in North China, the Yangtze River Delta, and the Pearl River Delta (top to bottom). Columns run from 2020 to 2024. Red lines outline metropolitan areas over the nighttime lights. Each row holds the geographic extent fixed.}
    \label{app:north_china_tpas_2020-2024}
    \label{yangtze_river_delta_tpas_2020-2024}
    \label{pearl_river_delta_tpas_2020-2024}
\end{figure*}

\newpage
In Figure~\ref{all_regions_satmaepp_2020-2024}, SatMAE++ identifies small clusters along the coast, whereas SelectiveMAE covers much larger contiguous areas in North China.
TPAS delineates multiple centers within the same corridors, keeping the intervening gaps visible across years.
Figure~\ref{app:north_china_tpas_2020-2024} shows how these boundaries follow local patterns of light.
\newpage

\paragraph{Regional structure.}
Figure~\ref{app:north_china_tpas_2020-2024} shows how TPAS handles three distinct spatial patterns.
In North China, dark gaps separate bright concentrations of activity.
The footprint around Shijiazhuang on the left widens in 2023 and 2024, while the bright core to the east remains distinct.
The maps thus retain the separation between centers as their outer boundaries change.

In the Yangtze River Delta, bright corridors connect neighboring settlements across much of the image.
TPAS traces the continuous lit area south of the estuary while separating adjoining cores inland.
In the Pearl River Delta, the outer boundary follows the transition from an intensely lit center to a much darker northern fringe.
Even where the light is nearly continuous, TPAS separates neighboring cores.
Clustering traces the outer extent of persistent activity. The watershed then separates cores where the connections between them narrow.
\newpage

\subsection{Complete Comparison Results}
\label{sec:complete-comparison}

\paragraph{Urban economic metrics.}
Tables~\ref{tab:annual-full-2020}--\ref{tab:annual-full-2024} report the annual estimates for all ten methods.
The Zipf columns give the rank--size slope and the two-sided $p$-value for the hypothesis $\beta=-1$.
The spatial metrics assess the distribution of industrial firms relative to metropolitan land ($D$), the gradient of secondary-sector employment ($\rho_E$), and the fit of the population density gradient ($R^2$).

The first three scaling columns give population elasticities for GDP and value added in the secondary (II) and tertiary (III) sectors.
The next four cover primary schools (Pri.), secondary schools (Sec.), beds in hospitals and health centers (Beds), and subdistrict offices (Off.).
In Table~\ref{tab:annual-full-2020}, $\hat\beta_1$ through $\hat\beta_7$ correspond to no schooling, preschool, primary school, junior high school, senior high school, junior college, and undergraduate-level education or higher.

\twocolumn[{%
\begin{minipage}{\textwidth}
    \captionsetup{type=table,skip=5pt}
    \centering
    \small
    \setlength{\tabcolsep}{1.8pt}
    \renewcommand{\arraystretch}{1.12}
    \resizebox{\textwidth}{!}{%
    \begin{tabular}{@{}l@{\hspace{.85em}}r@{\hspace{.8em}}r@{\hspace{.85em}}rrr@{\hspace{.85em}}rrr@{\hspace{.8em}}rrrr@{\hspace{.85em}}rrrrrrr@{}}
    \toprule
    & \multicolumn{2}{c}{\textbf{Zipf's law}} & \multicolumn{3}{c}{\textbf{Spatial metrics}} & \multicolumn{7}{c}{\textbf{Urban scaling laws}} & \multicolumn{7}{c}{\textbf{Distributions of skill}} \\
    \cmidrule(lr){2-3}\cmidrule(lr){4-6}\cmidrule(lr){7-9}\cmidrule(lr){10-13}\cmidrule(lr){14-20}
    Method & $\hat\beta$ & $p$ & $D\!\downarrow$ & $\rho_E\!\downarrow$ & $R^2\!\uparrow$ & GDP & II & III & Pri. & Sec. & Beds & Off. & $\hat\beta_{1}$ & $\hat\beta_{2}$ & $\hat\beta_{3}$ & $\hat\beta_{4}$ & $\hat\beta_{5}$ & $\hat\beta_{6}$ & $\hat\beta_{7}$ \\
    \midrule
    Cities            & \textminus{}0.681 & $<\!0.001$ & 0.725 & \textminus{}0.547 & 0.869 &
        0.980 & 1.080 & 0.983 &  0.772 & 0.763 & 0.883 & 0.583 &
        0.898 & 0.914 & 0.986 & 1.045 & 1.069 & 1.000 & 1.025 \\
    Top 500 Counties  & \textminus{}3.236 & $<\!0.001$ & 0.698 & \textminus{}0.717 & \textbf{0.987} &
        0.618 & 0.659 & 0.632 &  0.230 & 0.397 & 0.163 & 0.449 &
        0.329 & 0.743 & 0.603 & 0.831 & 1.148 & 1.500 & 1.863 \\
    Watershed         & \textminus{}1.292 & $<\!0.001$ & 0.690 & \textminus{}0.658 & \underline{0.973} &
        0.948 & 0.909 & 0.983 &  1.101 & 1.016 & 1.011 & 1.018 &
        0.922 & 0.973 & 0.955 & 0.997 & 1.043 & 1.029 & 1.083 \\
    CAE               & \underline{\textminus{}0.979} & 0.004 & 0.446 & \textbf{\textminus{}0.767} & 0.935 &
        1.010 & 0.979 & 1.055 &  0.926 & 0.926 & 0.900 & 0.952 &
        0.845 & 0.926 & 0.892 & 0.941 & 1.061 & 1.161 & 1.272 \\
    ViT Autoencoder   & \textminus{}0.945 & $<\!0.001$ & 0.455 & \underline{\textminus{}0.762} & 0.939 &
        1.037 & 1.018 & 1.080 &  0.913 & 0.913 & 0.921 & 0.936 &
        0.839 & 0.932 & 0.895 & 0.948 & 1.060 & 1.145 & 1.247 \\
    Single-Scene      & \textminus{}0.950 & $<\!0.001$ & \underline{0.444} & \textminus{}0.435 & 0.964 &
        1.089 & 1.125 & 1.121 &  0.872 & 0.883 & 0.923 & 0.931 &
        0.901 & 0.943 & 0.923 & 0.986 & 1.061 & 1.137 & 1.217 \\
    SatSwinMAE        & \textminus{}0.858 & $<\!0.001$ & 0.450 & \textminus{}0.713 & 0.946 &
        1.026 & 1.034 & 1.068 &  0.920 & 0.917 & 0.918 & 0.945 &
        0.859 & 0.911 & 0.898 & 0.956 & 1.071 & 1.161 & 1.253 \\
    SatMAE++          & \textminus{}0.902 & $<\!0.001$ & 0.494 & \textminus{}0.718 & 0.954 &
        1.069 & 1.082 & 1.115 &  0.894 & 0.917 & 0.948 & 0.927 &
        0.891 & 0.934 & 0.926 & 0.956 & 1.039 & 1.120 & 1.201 \\
    SelectiveMAE      & \textminus{}0.973 & $<\!0.001$ & 0.450 & \textminus{}0.722 & 0.966 &
        1.055 & 1.059 & 1.070 &  0.938 & 0.923 & 0.955 & 0.932 &
        0.918 & 0.969 & 0.946 & 0.981 & 1.018 & 1.089 & 1.158 \\
    \midrule
    \textbf{TPAS}     & \textbf{\textminus{}1.002}\rlap{\textsuperscript{*}} & 0.690 & \textbf{0.420} & \textminus{}0.760 & 0.964 &
        1.065 & 1.055 & 1.103 &  0.921 & 0.950 & 0.918 & 0.979 &
        0.844 & 0.891 & 0.900 & 0.948 & 1.077 & 1.186 & 1.314 \\
    \bottomrule
    \end{tabular}}
    \caption{Urban economic metrics in 2020. The two-sided $p$-value tests $\beta=-1$. A star marks $p>0.05$. Bold and underlining indicate first and second place for $|\hat\beta+1|$, $D$, $\rho_E$, and $R^2$ before rounding. The first three scaling columns cover output and the next four cover public services. Skill elasticities follow increasing educational attainment. All runs gave negative population density slopes, so we report only $R^2$.}
    \label{tab:annual-full-2020}
\end{minipage}\par\vspace{10pt}

\begin{minipage}{\textwidth}
    \captionsetup{type=table,skip=5pt}
    \centering
    \small
    \setlength{\tabcolsep}{3pt}
    \renewcommand{\arraystretch}{1.02}
    \begin{tabular*}{\textwidth}{@{\extracolsep{\fill}}lrrrrrrrrrrrr@{}}
    \toprule
    & \multicolumn{2}{c}{\textbf{Zipf's law}} & \multicolumn{3}{c}{\textbf{Spatial metrics}} & \multicolumn{7}{c}{\textbf{Urban scaling laws}} \\
    \cmidrule(lr){2-3}\cmidrule(lr){4-6}\cmidrule(lr){7-9}\cmidrule(lr){10-13}
    Method & $\hat\beta$ & $p$ & $D\!\downarrow$ & $\rho_E\!\downarrow$ & $R^2\!\uparrow$ & GDP & II & III & Pri. & Sec. & Beds & Off. \\
    \midrule
    Cities            & \textminus{}0.664 & $<\!0.001$ & 0.725 & \textminus{}0.542 & 0.924 &
        1.045 & 1.149 & 1.041 &  0.831 & 0.904 & 0.955 & 0.579 \\
    Top 500 Counties  & \textminus{}3.671 & $<\!0.001$ & 0.710 & \textminus{}0.693 & 0.983 &
        0.759 & 0.680 & 0.759 &  0.285 & 0.361 & 0.470 & 0.671 \\
    Watershed         & \textminus{}1.317 & $<\!0.001$ & 0.687 & \textminus{}0.646 & 0.979 &
        0.878 & 0.832 & 0.903 &  1.109 & 1.002 & 1.026 & 0.995 \\
    CAE               & \textminus{}0.796 & $<\!0.001$ & 0.465 & \textminus{}0.749 & 0.970 &
        1.107 & 1.079 & 1.171 &  0.984 & 0.986 & 0.983 & 0.997 \\
    ViT Autoencoder   & \textminus{}0.813 & $<\!0.001$ & 0.457 & \underline{\textminus{}0.758} & 0.973 &
        1.114 & 1.090 & 1.159 &  0.992 & 0.964 & 0.967 & 0.984 \\
    Single-Scene      & \textminus{}0.873 & $<\!0.001$ & \textbf{0.442} & \textminus{}0.461 & 0.956 &
        1.125 & 1.165 & 1.145 &  0.968 & 0.959 & 0.978 & 0.963 \\
    SatSwinMAE        & \underline{\textminus{}0.886} & $<\!0.001$ & 0.470 & \textminus{}0.751 & 0.983 &
        1.117 & 1.110 & 1.153 &  1.005 & 0.980 & 0.995 & 0.956 \\
    SatMAE++          & \textminus{}0.725 & $<\!0.001$ & 0.506 & \textminus{}0.715 & \underline{0.986} &
        1.104 & 1.111 & 1.152 &  0.956 & 0.972 & 0.997 & 0.969 \\
    SelectiveMAE      & \textminus{}0.797 & $<\!0.001$ & \underline{0.443} & \textminus{}0.658 & 0.986 &
        1.055 & 1.049 & 1.070 &  0.988 & 0.952 & 0.964 & 0.968 \\
    \midrule
    \textbf{TPAS}     & \textbf{\textminus{}0.996}\rlap{\textsuperscript{*}} & 0.706 & 0.451 & \textbf{\textminus{}0.762} & \textbf{0.992} &
        1.161 & 1.124 & 1.206 &  0.892 & 0.915 & 0.951 & 0.960 \\
    \bottomrule
    \end{tabular*}
    \caption{Urban economic metrics in 2021. TPAS has the Zipf slope closest to $-1$, the strongest negative employment gradient, and the highest density gradient $R^2$. Notation and ranking follow Table~\ref{tab:annual-full-2020}.}
    \label{tab:annual-full-2021}
\end{minipage}\par\vspace{10pt}

\begin{minipage}{\textwidth}
    \captionsetup{type=table,skip=5pt}
    \centering
    \small
    \setlength{\tabcolsep}{3pt}
    \renewcommand{\arraystretch}{1.02}
    \begin{tabular*}{\textwidth}{@{\extracolsep{\fill}}lrrrrrrrrrrrr@{}}
    \toprule
    & \multicolumn{2}{c}{\textbf{Zipf's law}} & \multicolumn{3}{c}{\textbf{Spatial metrics}} & \multicolumn{7}{c}{\textbf{Urban scaling laws}} \\
    \cmidrule(lr){2-3}\cmidrule(lr){4-6}\cmidrule(lr){7-9}\cmidrule(lr){10-13}
    Method & $\hat\beta$ & $p$ & $D\!\downarrow$ & $\rho_E\!\downarrow$ & $R^2\!\uparrow$ & GDP & II & III & Pri. & Sec. & Beds & Off. \\
    \midrule
    Cities            & \textminus{}0.667 & $<\!0.001$ & 0.724 & \textminus{}0.536 & 0.928 &
        1.051 & 1.157 & 1.051 &  0.827 & 0.903 & 0.961 & 0.577 \\
    Top 500 Counties  & \textminus{}3.638 & $<\!0.001$ & 0.711 & \textminus{}0.691 & 0.984 &
        0.716 & 0.610 & 0.714 &  0.273 & 0.348 & 0.448 & 0.691 \\
    Watershed         & \textminus{}1.269 & $<\!0.001$ & 0.671 & \textminus{}0.618 & 0.976 &
        0.950 & 0.922 & 0.989 &  1.089 & 0.998 & 1.029 & 1.044 \\
    CAE               & \textminus{}0.702 & $<\!0.001$ & 0.467 & \textminus{}0.723 & 0.973 &
        1.099 & 1.094 & 1.146 &  0.991 & 0.994 & 1.009 & 0.951 \\
    ViT Autoencoder   & \textminus{}0.791 & $<\!0.001$ & 0.456 & \underline{\textminus{}0.749} & 0.990 &
        1.065 & 1.034 & 1.127 &  0.968 & 0.957 & 0.977 & 0.983 \\
    Single-Scene      & \textminus{}0.632 & $<\!0.001$ & 0.616 & \textminus{}0.176 & 0.974 &
        1.045 & 1.062 & 1.075 &  1.020 & 0.955 & 1.001 & 0.906 \\
    SatSwinMAE        & \textminus{}0.397 & $<\!0.001$ & 0.507 & \textminus{}0.632 & 0.978 &
        1.109 & 1.199 & 1.137 &  1.032 & 0.945 & 0.983 & 0.880 \\
    SatMAE++          & \textminus{}0.743 & $<\!0.001$ & 0.497 & \textminus{}0.715 & 0.974 &
        1.097 & 1.094 & 1.136 &  0.915 & 0.948 & 0.971 & 1.012 \\
    SelectiveMAE      & \underline{\textminus{}0.854} & $<\!0.001$ & \underline{0.448} & \textminus{}0.718 & \underline{0.993} &
        1.065 & 1.042 & 1.089 &  1.004 & 0.978 & 0.980 & 0.976 \\
    \midrule
    \textbf{TPAS}     & \textbf{\textminus{}1.007}\rlap{\textsuperscript{*}} & 0.408 & \textbf{0.429} & \textbf{\textminus{}0.778} & \textbf{0.993} &
        1.165 & 1.128 & 1.218 &  0.894 & 0.935 & 0.972 & 0.991 \\
    \bottomrule
    \end{tabular*}
    \caption{Urban economic metrics in 2022. TPAS and ViT Autoencoder both satisfy all seven scaling conditions. Their Zipf slopes differ by $0.216$. Notation follows Table~\ref{tab:annual-full-2020}.}
    \label{tab:annual-full-2022}
\end{minipage}\par\vspace{8pt}
}]

\paragraph{City size and economic activity.}
TPAS yields the Zipf slope closest to $-1$ in every year.
Its estimates range from $-1.007$ to $-0.996$, with two-sided $p$-values between $0.408$ and $0.801$.
For every baseline, the test rejects a slope of $-1$ in all five years ($p<0.005$).

The boundaries that TPAS delineates each year also satisfy all seven scaling conditions.

\newpage

\noindent
Across the five years, output elasticities range from $1.055$ to $1.218$, while public service elasticities range from $0.892$ to $0.991$.
The contrast is especially informative in 2022 (Table~\ref{tab:annual-full-2022}).
TPAS and ViT Autoencoder both recover the expected scaling patterns, yet their Zipf slopes are $-1.007$ and $-0.791$, respectively.
Both delineations capture the relationship between population and output, but only TPAS also recovers the relative sizes of cities predicted by Zipf's law.

\twocolumn[{%
\begin{minipage}{\textwidth}
    \captionsetup{type=table,skip=5pt}
    \centering
    \small
    \setlength{\tabcolsep}{3pt}
    \renewcommand{\arraystretch}{1.07}
    \begin{tabular*}{\textwidth}{@{\extracolsep{\fill}}lrrrrrrrrrrrr@{}}
    \toprule
    & \multicolumn{2}{c}{\textbf{Zipf's law}} & \multicolumn{3}{c}{\textbf{Spatial metrics}} & \multicolumn{7}{c}{\textbf{Urban scaling laws}} \\
    \cmidrule(lr){2-3}\cmidrule(lr){4-6}\cmidrule(lr){7-9}\cmidrule(lr){10-13}
    Method & $\hat\beta$ & $p$ & $D\!\downarrow$ & $\rho_E\!\downarrow$ & $R^2\!\uparrow$ & GDP & II & III & Pri. & Sec. & Beds & Off. \\
    \midrule
    Cities            & \textminus{}0.667 & $<\!0.001$ & 0.723 & \textminus{}0.528 & 0.907 &
        1.040 & 1.138 & 1.046 &  0.826 & 0.891 & 0.955 & 0.561 \\
    Top 500 Counties  & \textminus{}3.616 & $<\!0.001$ & 0.710 & \textminus{}0.689 & 0.981 &
        0.739 & 0.644 & 0.725 &  0.318 & 0.343 & 0.419 & 0.681 \\
    Watershed         & \textminus{}1.219 & $<\!0.001$ & 0.682 & \textminus{}0.632 & 0.918 &
        0.922 & 0.861 & 0.974 &  0.988 & 0.973 & 1.051 & 1.003 \\
    CAE               & \textminus{}0.822 & $<\!0.001$ & 0.452 & \underline{\textminus{}0.760} & 0.960 &
        1.119 & 1.075 & 1.176 &  0.997 & 0.979 & 0.969 & 1.010 \\
    ViT Autoencoder   & \textminus{}0.828 & $<\!0.001$ & 0.468 & \textminus{}0.756 & 0.978 &
        1.080 & 1.044 & 1.138 &  0.991 & 0.960 & 0.965 & 0.976 \\
    Single-Scene      & \textminus{}0.760 & $<\!0.001$ & 0.466 & \textminus{}0.153 & 0.840 &
        1.144 & 1.189 & 1.168 &  0.939 & 0.962 & 0.992 & 0.963 \\
    SatSwinMAE        & \underline{\textminus{}0.904} & $<\!0.001$ & 0.469 & \textminus{}0.743 & \underline{0.987} &
        1.134 & 1.113 & 1.181 &  0.938 & 0.940 & 0.987 & 0.956 \\
    SatMAE++          & \textminus{}0.840 & $<\!0.001$ & 0.492 & \textminus{}0.737 & 0.981 &
        1.107 & 1.091 & 1.146 &  0.909 & 0.951 & 1.012 & 1.003 \\
    SelectiveMAE      & \textminus{}0.890 & $<\!0.001$ & \underline{0.434} & \textminus{}0.706 & 0.953 &
        1.067 & 1.061 & 1.088 &  0.999 & 0.973 & 0.980 & 0.973 \\
    \midrule
    \textbf{TPAS}     & \textbf{\textminus{}1.003}\rlap{\textsuperscript{*}} & 0.801 & \textbf{0.419} & \textbf{\textminus{}0.761} & \textbf{0.988} &
        1.127 & 1.110 & 1.160 &  0.926 & 0.931 & 0.963 & 0.961 \\
    \bottomrule
    \end{tabular*}
    \caption{Urban economic metrics in 2023. Both TPAS and CAE yield strongly negative employment gradients. The TPAS centers also give a closer fit to the population density gradient.}
    \label{tab:annual-full-2023}
\end{minipage}\par\vspace{10pt}

\begin{minipage}{\textwidth}
    \captionsetup{type=table,skip=5pt}
    \centering
    \small
    \setlength{\tabcolsep}{3pt}
    \renewcommand{\arraystretch}{1.07}
    \begin{tabular*}{\textwidth}{@{\extracolsep{\fill}}lrrrrrrrrrrrr@{}}
    \toprule
    & \multicolumn{2}{c}{\textbf{Zipf's law}} & \multicolumn{3}{c}{\textbf{Spatial metrics}} & \multicolumn{7}{c}{\textbf{Urban scaling laws}} \\
    \cmidrule(lr){2-3}\cmidrule(lr){4-6}\cmidrule(lr){7-9}\cmidrule(lr){10-13}
    Method & $\hat\beta$ & $p$ & $D\!\downarrow$ & $\rho_E\!\downarrow$ & $R^2\!\uparrow$ & GDP & II & III & Pri. & Sec. & Beds & Off. \\
    \midrule
    Cities            & \textminus{}0.665 & $<\!0.001$ & 0.722 & \textminus{}0.527 & 0.920 &
        1.021 & 1.119 & 1.023 &  0.824 & 0.885 & 0.951 & 0.570 \\
    Top 500 Counties  & \textminus{}3.577 & $<\!0.001$ & 0.709 & \textminus{}0.686 & 0.984 &
        0.787 & 0.665 & 0.783 &  0.285 & 0.328 & 0.412 & 0.684 \\
    Watershed         & \textminus{}1.210 & $<\!0.001$ & 0.662 & \textminus{}0.610 & 0.951 &
        0.916 & 0.876 & 0.961 &  1.029 & 0.968 & 1.043 & 1.021 \\
    CAE               & \textminus{}0.852 & $<\!0.001$ & 0.459 & \underline{\textminus{}0.753} & 0.976 &
        1.113 & 1.080 & 1.167 &  0.985 & 0.978 & 0.977 & 1.040 \\
    ViT Autoencoder   & \textminus{}0.813 & $<\!0.001$ & 0.465 & \textminus{}0.752 & 0.977 &
        1.077 & 1.033 & 1.127 &  0.992 & 0.956 & 0.962 & 0.997 \\
    Single-Scene      & \underline{\textminus{}0.864} & $<\!0.001$ & \underline{0.424} & \textminus{}0.458 & 0.982 &
        1.106 & 1.140 & 1.139 &  0.942 & 0.953 & 0.985 & 0.971 \\
    SatSwinMAE        & \textminus{}0.603 & $<\!0.001$ & 0.469 & \textminus{}0.647 & 0.970 &
        1.087 & 1.138 & 1.136 &  0.988 & 0.951 & 0.989 & 0.903 \\
    SatMAE++          & \textminus{}0.764 & $<\!0.001$ & 0.502 & \textminus{}0.712 & \underline{0.992} &
        1.077 & 1.079 & 1.126 &  0.909 & 0.938 & 0.966 & 0.982 \\
    SelectiveMAE      & \textminus{}0.816 & $<\!0.001$ & 0.428 & \textminus{}0.588 & 0.971 &
        1.079 & 1.088 & 1.092 &  1.003 & 0.974 & 0.963 & 1.003 \\
    \midrule
    \textbf{TPAS}     & \textbf{\textminus{}0.997}\rlap{\textsuperscript{*}} & 0.772 & \textbf{0.416} & \textbf{\textminus{}0.772} & \textbf{0.993} &
        1.104 & 1.105 & 1.144 &  0.916 & 0.937 & 0.964 & 0.975 \\
    \bottomrule
    \end{tabular*}
    \caption{Urban economic metrics in 2024. TPAS achieves the lowest industrial dissimilarity and the highest density gradient $R^2$. A star marks $p>0.05$ for the Zipf test. Ranking follows Table~\ref{tab:annual-full-2020}.}
    \label{tab:annual-full-2024}
\end{minipage}\par\vspace{10pt}

\begin{minipage}{\textwidth}
    \captionsetup{type=table,skip=5pt}
    \centering
    \small
    \setlength{\tabcolsep}{1.8pt}
    \renewcommand{\arraystretch}{1.12}
    \resizebox{\textwidth}{!}{%
    \begin{tabular}{@{}l@{\hspace{1.0em}}ccc@{\hspace{1.0em}}ccc@{\hspace{1.0em}}ccc@{\hspace{1.0em}}ccc@{\hspace{1.0em}}ccc@{}}
    \toprule
    & \multicolumn{3}{c}{\textbf{2020}} & \multicolumn{3}{c}{\textbf{2021}} & \multicolumn{3}{c}{\textbf{2022}} & \multicolumn{3}{c}{\textbf{2023}} & \multicolumn{3}{c}{\textbf{2024}} \\
    \cmidrule(lr){2-4}\cmidrule(lr){5-7}\cmidrule(lr){8-10}\cmidrule(lr){11-13}\cmidrule(lr){14-16}
    Method & Month & Grad. & Probe & Month & Grad. & Probe & Month & Grad. & Probe & Month & Grad. & Probe & Month & Grad. & Probe \\
    \midrule
    CAE               & 0.143 & \underline{0.049} & \underline{0.413} &  0.160 & 0.059 & \underline{0.414} &  \underline{0.126} & \underline{0.043} & \underline{0.439} &  \underline{0.196} & \underline{0.067} & \underline{0.413} &  \underline{0.155} & \underline{0.055} & 0.474 \\
    ViT Autoencoder   & \underline{0.133} & 0.051 & 0.470 &  \underline{0.140} & \underline{0.058} & 0.477 &  0.172 & 0.047 & 0.489 &  0.201 & 0.071 & 0.499 &  0.165 & 0.056 & 0.485 \\
    Single-Scene      & 0.220 & 0.175 & 0.430 &  0.203 & 0.187 & 0.434 &  0.230 & 0.203 & 0.440 &  0.251 & 0.134 & 0.439 &  0.228 & 0.182 & \underline{0.440} \\
    SatSwinMAE        & 0.648 & 0.797 & 0.477 &  0.758 & 0.805 & 0.476 &  0.646 & 0.774 & 0.479 &  0.819 & 0.861 & 0.486 &  0.627 & 0.868 & 0.467 \\
    SatMAE++          & 2.018 & 0.808 & 0.521 &  0.942 & 0.838 & 0.509 &  0.397 & 0.808 & 0.525 &  1.153 & 0.890 & 0.511 &  0.598 & 0.902 & 0.517 \\
    SelectiveMAE      & 0.554 & 0.908 & 0.511 &  0.592 & 0.955 & 0.505 &  0.560 & 0.927 & 0.523 &  0.645 & 1.013 & 0.516 &  0.620 & 1.033 & 0.513 \\
    \midrule
    \textbf{TPAS}     & \textbf{0.117} & \textbf{0.030} & \textbf{0.383} &  \textbf{0.132} & \textbf{0.039} & \textbf{0.386} &  \textbf{0.097} & \textbf{0.030} & \textbf{0.280} &  \textbf{0.144} & \textbf{0.044} & \textbf{0.286} &  \textbf{0.114} & \textbf{0.038} & \textbf{0.256} \\
    \bottomrule
    \end{tabular}}
    \caption{Geographic holdout errors for 2020--2024. Month and Grad. report hidden-month MSE and spatial gradient MSE in units of $10^{-2}$ and $10^{-3}$, respectively. Probe reports frozen probe NMSE. Bold and underlining mark the lowest and second-lowest errors in each column before rounding.}
    \label{tab:learning-full}
\end{minipage}\par\vspace{8pt}
}]

\paragraph{Skill sorting.}
In 2020, the TPAS elasticities rise at every education level, from $0.844$ for residents with no schooling to $1.314$ for those at the undergraduate level or above.
The elasticity first exceeds one at senior high school.
Residents in each of the three highest education groups thus account for a larger share of the population in larger metropolitan areas.
Every baseline reverses the ordering at least once.

\newpage

\paragraph{Location of activity.}
TPAS achieves the lowest industrial dissimilarity in four years.
In 2022, for example, $D$ is $0.429$ for TPAS and $0.448$ for its closest competitor, SelectiveMAE.
From 2021 through 2024, TPAS centers also yield the most negative employment gradient and the highest density gradient $R^2$ each year.
Together, these results connect the extent of metropolitan land to the distribution of firms and the inferred centers to concentrations of jobs and residents.

\clearpage

\paragraph{Learning from nighttime lights.}
For each tile, we average the errors from predicting even months from odd months and vice versa. We then give all 62 geographically held-out tiles equal weight.
TPAS has the lowest error in all 15 comparisons in Table~\ref{tab:learning-full}.
Relative to the strongest baseline for each metric and year, it reduces hidden-month MSE by 5.7\% to 26.5\% and spatial gradient MSE by 30.0\% to 37.6\%.
The gradient gains show that TPAS preserves the local changes in brightness that help locate urban edges.
\par\medskip
The frozen probe tests whether the features used for clustering retain this information.
In 2024, a linear probe on TPAS features achieves an NMSE of $0.256$, a 42.0\% reduction relative to Single-Scene ($0.440$), the strongest baseline for this task.
The probe also favors TPAS in each of the other four years.
\par\medskip
Figures~\ref{held-out_month_comparison_1_2020}--\ref{held-out_month_comparison_3_2020} show the same three held-out tiles in 2020.
On tile 111, the CAE and ViT Autoencoder maps both show a bright patch of prediction error at the upper edge.
TPAS reduces the extent and intensity of this patch.
On tiles 150 and 130, the broad areas of high prediction error visible for SatMAE++ largely disappear with TPAS.
The gradient maps provide a complementary view.
The bright rings around local features in the SatSwinMAE and SelectiveMAE maps are much fainter for TPAS, indicating closer recovery of the transitions between bright and dim locations.

\bigskip

\subsection{Complete Ablation Results}
\label{sec:complete-ablation}

Table~\ref{tab:ablation-full-2020} compares the four training objectives on all six economic metrics.
The full model yields the Zipf slope closest to $-1$, the lowest industrial dissimilarity, and the best fit to the population density gradient.
The first two rows each remove one training signal.
Visible-Only AE removes both, so each view reconstructs its visible months and the two views share network weights without an explicit alignment loss.
\par\medskip
\paragraph{Cross-month prediction.}
With spatial consensus in place, adding the hidden-month loss moves the Zipf slope from $-1.017$ to $-1.002$ and lowers industrial dissimilarity from $0.427$ to $0.420$.
The employment gradient becomes more negative, and the density gradient $R^2$ rises from $0.954$ to $0.964$.
A model that predicts unseen months must infer which spatial patterns recur.
The gains in both gradients suggest that these recurring patterns help locate concentrations of jobs and residents.
\par\medskip
\paragraph{Spatial consensus.}
When both views reconstruct the full year, aligning their features at each pixel moves the Zipf slope from $-1.035$ to $-1.002$ and raises the density gradient $R^2$ from $0.955$ to $0.964$.
The clearest gain from consensus lies in the relative population sizes of the regions.
Only the full model yields a slope statistically consistent with Zipf's law ($p=0.690$).

\newpage

\begingroup
\setlength{\intextsep}{8pt}
\begin{figure}[!ht]
    \centering
    \captionsetup{skip=8pt}
    \includegraphics[width=0.493\columnwidth]{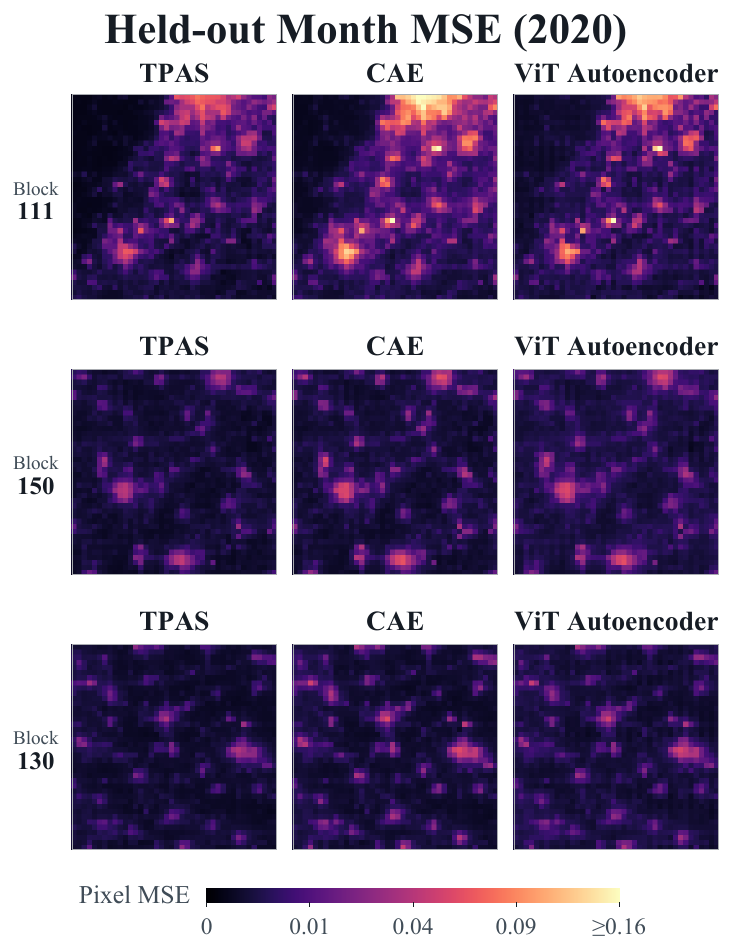}\hfill%
    \includegraphics[width=0.493\columnwidth]{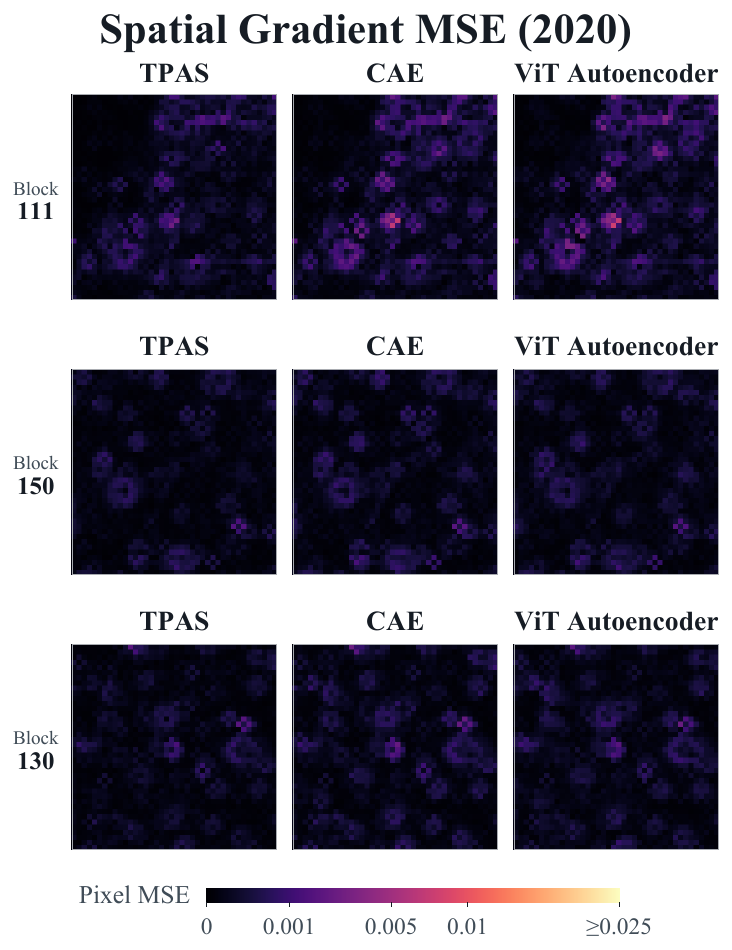}%
    \caption{Hidden-month MSE (left) and spatial gradient MSE (right) for TPAS, CAE, and ViT Autoencoder in 2020. Rows show tiles 111, 150, and 130. Brighter pixels indicate larger errors.}
    \label{held-out_month_comparison_1_2020}
    \label{spatial_gradient_comparison_1_2020}
\end{figure}

\begin{figure}[!ht]
    \centering
    \captionsetup{skip=8pt}
    \includegraphics[width=0.493\columnwidth]{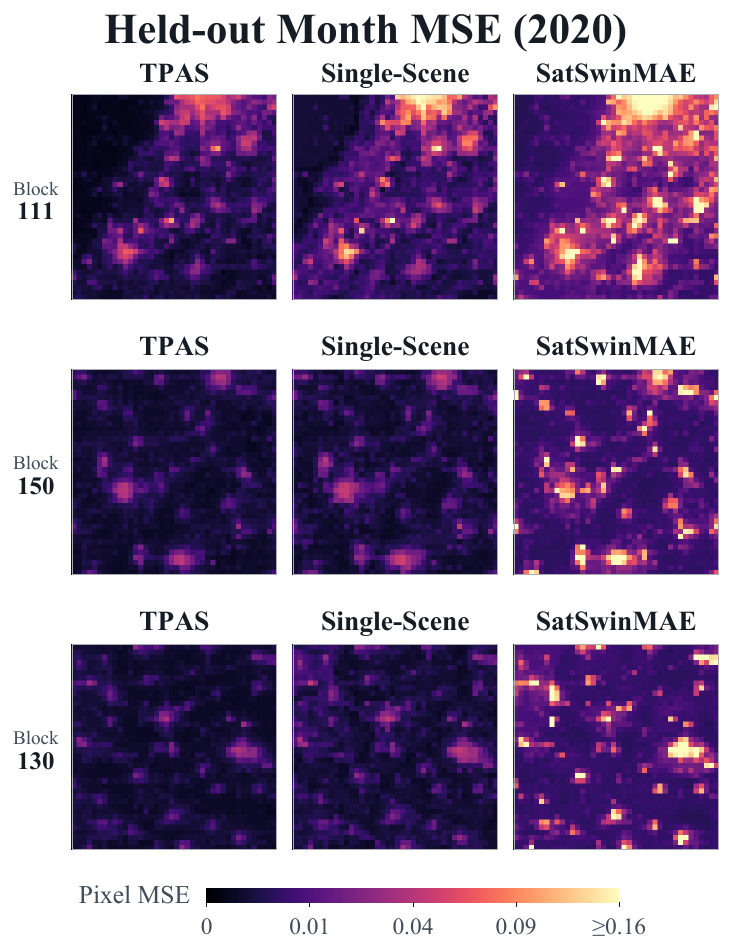}\hfill%
    \includegraphics[width=0.493\columnwidth]{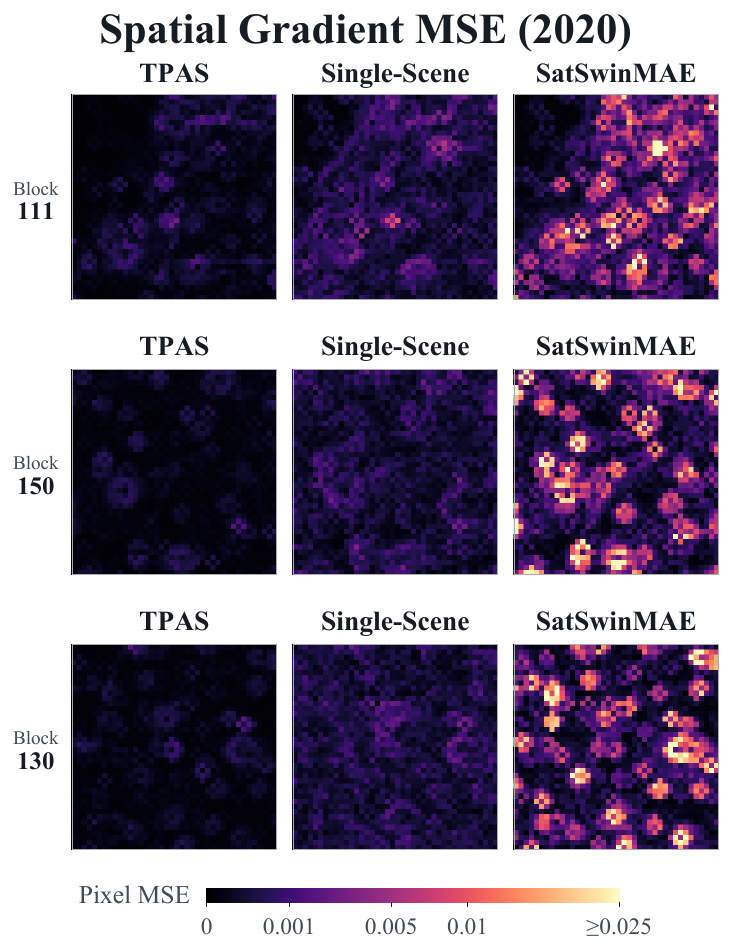}%
    \caption{Hidden-month MSE (left) and spatial gradient MSE (right) for TPAS, Single-Scene, and SatSwinMAE on the same three tiles in 2020.}
    \label{held-out_month_comparison_2_2020}
    \label{spatial_gradient_comparison_2_2020}
\end{figure}

\begin{figure}[!ht]
    \centering
    \captionsetup{skip=8pt}
    \includegraphics[width=0.493\columnwidth]{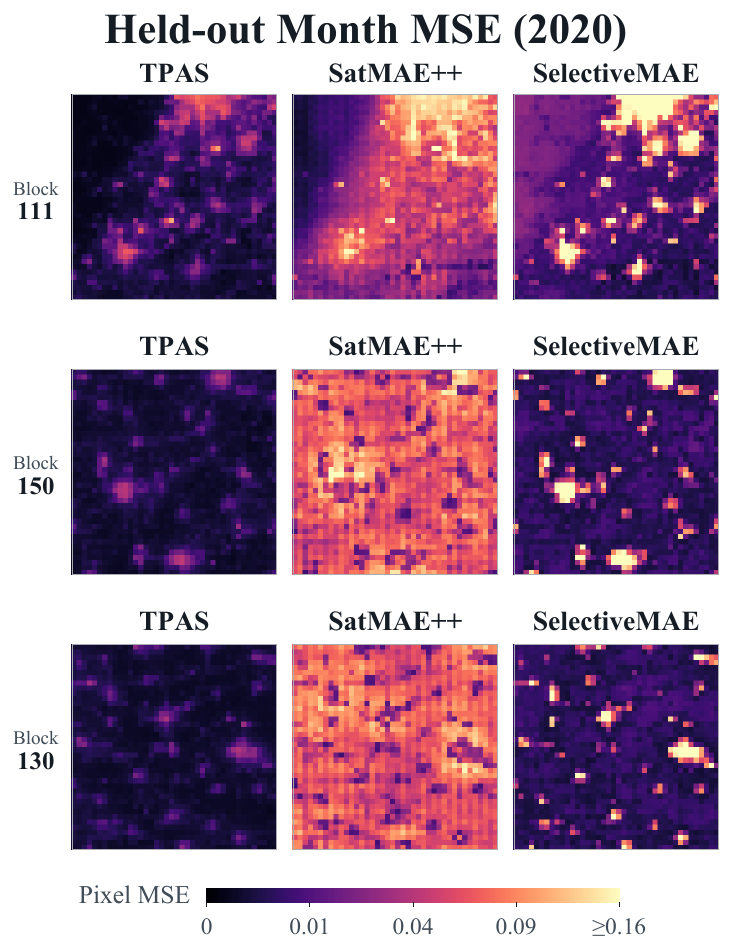}\hfill%
    \includegraphics[width=0.493\columnwidth]{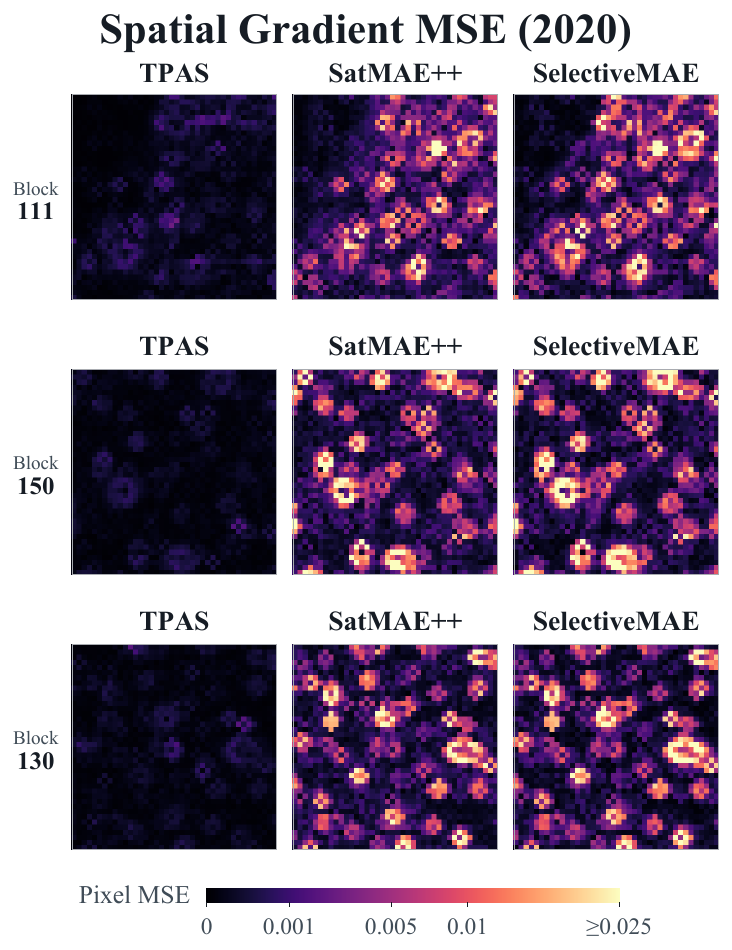}%
    \caption{Hidden-month MSE (left) and spatial gradient MSE (right) for TPAS, SatMAE++, and SelectiveMAE on the same three tiles in 2020.}
    \label{held-out_month_comparison_3_2020}
    \label{spatial_gradient_comparison_3_2020}
\end{figure}
\endgroup

\twocolumn[{%
\begin{minipage}{\textwidth}
    \captionsetup{type=table,skip=6pt}
    \centering
    \small
    \setlength{\tabcolsep}{1.8pt}
    \renewcommand{\arraystretch}{1.29}
    \resizebox{\textwidth}{!}{%
    \begin{tabular}{@{}l@{\hspace{.85em}}r@{\hspace{.8em}}r@{\hspace{.85em}}rrr@{\hspace{.85em}}rrr@{\hspace{.8em}}rrrr@{\hspace{.85em}}rrrrrrr@{}}
    \toprule
    & \multicolumn{2}{c}{\textbf{Zipf's law}} & \multicolumn{3}{c}{\textbf{Spatial metrics}} & \multicolumn{7}{c}{\textbf{Urban scaling laws}} & \multicolumn{7}{c}{\textbf{Distributions of skill}} \\
    \cmidrule(lr){2-3}\cmidrule(lr){4-6}\cmidrule(lr){7-9}\cmidrule(lr){10-13}\cmidrule(lr){14-20}
    Variant & $\hat\beta$ & $p$ & $D\!\downarrow$ & $\rho_E\!\downarrow$ & $R^2\!\uparrow$ & GDP & II & III & Pri. & Sec. & Beds & Off. & $\hat\beta_{1}$ & $\hat\beta_{2}$ & $\hat\beta_{3}$ & $\hat\beta_{4}$ & $\hat\beta_{5}$ & $\hat\beta_{6}$ & $\hat\beta_{7}$ \\
    \midrule
    No Hidden-Month Loss  & \underline{\textminus{}1.017} & 0.004 & 0.427 & \textminus{}0.753 & 0.954 &
        1.062 & 1.056 & 1.099 &  0.916 & 0.939 & 0.916 & 0.965 &
        0.851 & 0.896 & 0.902 & 0.945 & 1.077 & 1.186 & 1.311 \\
    No Spatial Consensus  & \textminus{}1.035 & $<\!0.001$ & \underline{0.427} & \textbf{\textminus{}0.766} & \underline{0.955} &
        1.068 & 1.051 & 1.116 &  0.910 & 0.928 & 0.907 & 0.980 &
        0.832 & 0.885 & 0.887 & 0.943 & 1.084 & 1.206 & 1.342 \\
    Visible-Only AE       & \textminus{}1.030 & $<\!0.001$ & 0.429 & \textminus{}0.745 & 0.944 &
        1.077 & 1.065 & 1.121 &  0.905 & 0.922 & 0.916 & 0.964 &
        0.826 & 0.890 & 0.893 & 0.946 & 1.080 & 1.197 & 1.332 \\
    \midrule
    \textbf{TPAS}         & \textbf{\textminus{}1.002}\rlap{\textsuperscript{*}} & 0.690 & \textbf{0.420} & \underline{\textminus{}0.760} & \textbf{0.964} &
        1.065 & 1.055 & 1.103 &  0.921 & 0.950 & 0.918 & 0.979 &
        0.844 & 0.891 & 0.900 & 0.948 & 1.077 & 1.186 & 1.314 \\
    \bottomrule
    \end{tabular}}
    \caption{Urban economic metrics for the 2020 ablations. Notation and ranking follow Table~\ref{tab:annual-full-2020}. A star marks $p>0.05$ for the Zipf test. The two values of $D$ shown as $0.427$ are ranked before rounding.}
    \label{tab:ablation-full-2020}
\end{minipage}\par\vspace{9pt}

\begin{minipage}[t]{\dimexpr(\textwidth-\columnsep)/2\relax}
\paragraph{Joint contribution.}
All four models recover the seven scaling relationships and the ordering of the skill elasticities.
The narrowest gap between consecutive skill elasticities occurs between preschool and primary school for every model.
This gap is largest for TPAS ($0.008$ versus $0.002$--$0.005$ for the ablations, using unrounded elasticities).
\par
\end{minipage}\hfill%
\begin{minipage}[t]{\dimexpr(\textwidth-\columnsep)/2\relax}
\noindent
Relative to Visible-Only AE, TPAS also lowers $D$ from $0.429$ to $0.420$ and raises the density gradient $R^2$ from $0.944$ to $0.964$.
Together, the two mechanisms improve the match between the mapped regions and the geography of firms and residents.
\par
\end{minipage}\par

\subsection{Results with Fixed 2020 Boundaries}
\label{sec:fixed_2020}
\medskip

\begin{minipage}{\textwidth}
    \captionsetup{type=table,skip=5pt}
    \centering
    \small
    \setlength{\tabcolsep}{3pt}
    \renewcommand{\arraystretch}{1.08}
    \begin{tabular*}{\textwidth}{@{\extracolsep{\fill}}lrrrrrrrrrrr@{}}
    \toprule
    & \multicolumn{1}{c}{\textbf{Zipf's law}} & \multicolumn{3}{c}{\textbf{Spatial metrics}} & \multicolumn{7}{c}{\textbf{Urban scaling laws}} \\
    \cmidrule(lr){2-2}\cmidrule(lr){3-5}\cmidrule(lr){6-8}\cmidrule(lr){9-12}
    Method & $\hat\beta$ & $D\!\downarrow$ & $\rho_E\!\downarrow$ & $R^2\!\uparrow$ & GDP & II & III & Pri. & Sec. & Beds & Off. \\
    \midrule
    Cities            & \textminus{}0.664 & 0.725 & \textminus{}0.542 & 0.924 &
        1.045 & 1.149 & 1.041 &  0.831 & 0.904 & 0.955 & 0.579 \\
    Top 500 Counties  & \textminus{}2.085 & 0.696 & \textminus{}0.713 & \underline{0.988} &
        0.325 & 0.347 & 0.297 &  0.248 & 0.326 & 0.404 & 0.374 \\
    Watershed         & \textminus{}1.127 & 0.709 & \textminus{}0.647 & 0.981 &
        0.838 & 0.812 & 0.835 &  0.972 & 0.959 & 0.978 & 0.973 \\
    CAE               & \textminus{}0.836 & 0.463 & \textminus{}0.712 & 0.979 &
        1.111 & 1.138 & 1.138 &  0.992 & 0.967 & 0.988 & 0.910 \\
    ViT Autoencoder   & \textminus{}0.817 & 0.467 & \textbf{\textminus{}0.721} & 0.975 &
        1.126 & 1.159 & 1.147 &  0.989 & 0.975 & 0.998 & 0.917 \\
    Single-Scene      & \textminus{}0.886 & 0.441 & \textminus{}0.399 & \textbf{0.989} &
        1.103 & 1.150 & 1.109 &  0.955 & 0.940 & 0.975 & 0.928 \\
    SatSwinMAE        & \textminus{}0.770 & 0.452 & \textminus{}0.692 & 0.986 &
        1.099 & 1.128 & 1.122 &  0.997 & 0.963 & 0.987 & 0.917 \\
    SatMAE++          & \textminus{}0.846 & 0.494 & \textminus{}0.687 & 0.983 &
        1.119 & 1.152 & 1.152 &  0.917 & 0.945 & 1.011 & 0.898 \\
    SelectiveMAE      & \underline{\textminus{}0.889} & \underline{0.441} & \textminus{}0.700 & 0.976 &
        1.060 & 1.085 & 1.062 &  0.971 & 0.958 & 0.993 & 0.911 \\
    \midrule
    \textbf{TPAS}     & \textbf{\textminus{}0.910} & \textbf{0.416} & \underline{\textminus{}0.719} & 0.984 &
        1.117 & 1.137 & 1.135 &  0.982 & 0.974 & 0.989 & 0.946 \\
    \bottomrule
    \end{tabular*}
    \caption{Urban economic metrics in 2021 with boundaries fixed in 2020. Bold and underlining mark first and second place before rounding. Zipf slopes are ranked by distance from $-1$. The scaling columns follow Table~\ref{tab:annual-full-2021}.}
    \label{tab:fixed-2020-2021}
\end{minipage}\par\vspace{11pt}

\begin{minipage}{\textwidth}
    \captionsetup{type=table,skip=5pt}
    \centering
    \small
    \setlength{\tabcolsep}{3pt}
    \renewcommand{\arraystretch}{1.08}
    \begin{tabular*}{\textwidth}{@{\extracolsep{\fill}}lrrrrrrrrrrr@{}}
    \toprule
    & \multicolumn{1}{c}{\textbf{Zipf's law}} & \multicolumn{3}{c}{\textbf{Spatial metrics}} & \multicolumn{7}{c}{\textbf{Urban scaling laws}} \\
    \cmidrule(lr){2-2}\cmidrule(lr){3-5}\cmidrule(lr){6-8}\cmidrule(lr){9-12}
    Method & $\hat\beta$ & $D\!\downarrow$ & $\rho_E\!\downarrow$ & $R^2\!\uparrow$ & GDP & II & III & Pri. & Sec. & Beds & Off. \\
    \midrule
    Cities            & \textminus{}0.667 & 0.724 & \textminus{}0.536 & 0.928 &
        1.051 & 1.157 & 1.051 &  0.827 & 0.903 & 0.961 & 0.577 \\
    Top 500 Counties  & \textminus{}2.106 & 0.695 & \textminus{}0.709 & \underline{0.988} &
        0.310 & 0.329 & 0.293 &  0.220 & 0.291 & 0.385 & 0.355 \\
    Watershed         & \textminus{}1.132 & 0.707 & \textminus{}0.644 & 0.982 &
        0.836 & 0.807 & 0.838 &  0.973 & 0.958 & 0.976 & 0.985 \\
    CAE               & \textminus{}0.836 & 0.463 & \textminus{}0.708 & 0.979 &
        1.107 & 1.133 & 1.138 &  1.001 & 0.966 & 0.986 & 0.914 \\
    ViT Autoencoder   & \textminus{}0.817 & 0.466 & \textbf{\textminus{}0.717} & 0.975 &
        1.121 & 1.154 & 1.147 &  0.998 & 0.971 & 0.993 & 0.919 \\
    Single-Scene      & \textminus{}0.881 & 0.439 & \textminus{}0.397 & \textbf{0.989} &
        1.101 & 1.148 & 1.109 &  0.954 & 0.942 & 0.971 & 0.931 \\
    SatSwinMAE        & \textminus{}0.768 & 0.450 & \textminus{}0.689 & 0.986 &
        1.095 & 1.125 & 1.121 &  1.006 & 0.962 & 0.983 & 0.919 \\
    SatMAE++          & \textminus{}0.841 & 0.492 & \textminus{}0.683 & 0.983 &
        1.116 & 1.148 & 1.150 &  0.920 & 0.944 & 1.008 & 0.899 \\
    SelectiveMAE      & \underline{\textminus{}0.888} & \underline{0.437} & \textminus{}0.698 & 0.975 &
        1.058 & 1.083 & 1.061 &  0.977 & 0.960 & 0.993 & 0.917 \\
    \midrule
    \textbf{TPAS}     & \textbf{\textminus{}0.907} & \textbf{0.414} & \underline{\textminus{}0.715} & 0.984 &
        1.114 & 1.133 & 1.135 &  0.985 & 0.974 & 0.987 & 0.950 \\
    \bottomrule
    \end{tabular*}
    \caption{Urban economic metrics in 2022 with boundaries fixed in 2020. TPAS attains the lowest industrial dissimilarity and the Zipf slope closest to $-1$. Notation follows Table~\ref{tab:fixed-2020-2021}.}
    \label{tab:fixed-2020-2022}
\end{minipage}\par\vspace{8pt}
}]

We hold each method's 2020 regions and centers fixed to test how well they describe economic activity in subsequent years.
Fixed boundaries also give planners a consistent basis for tracking whether schools and hospital beds keep pace with population growth.

\newpage

\noindent
For each year from 2021 to 2024, we aggregate county statistics using the original area overlaps, update population ranks, and recompute the five economic metrics (Tables~\ref{tab:fixed-2020-2021}--\ref{tab:fixed-2020-2024}).

\twocolumn[{%
\begin{minipage}{\textwidth}
    \captionsetup{type=table,skip=7pt}
    \centering
    \small
    \setlength{\tabcolsep}{3pt}
    \renewcommand{\arraystretch}{1.22}
    \begin{tabular*}{\textwidth}{@{\extracolsep{\fill}}lrrrrrrrrrrr@{}}
    \toprule
    & \multicolumn{1}{c}{\textbf{Zipf's law}} & \multicolumn{3}{c}{\textbf{Spatial metrics}} & \multicolumn{7}{c}{\textbf{Urban scaling laws}} \\
    \cmidrule(lr){2-2}\cmidrule(lr){3-5}\cmidrule(lr){6-8}\cmidrule(lr){9-12}
    Method & $\hat\beta$ & $D\!\downarrow$ & $\rho_E\!\downarrow$ & $R^2\!\uparrow$ & GDP & II & III & Pri. & Sec. & Beds & Off. \\
    \midrule
    Cities            & \textminus{}0.667 & 0.723 & \textminus{}0.528 & 0.907 &
        1.040 & 1.138 & 1.046 &  0.826 & 0.891 & 0.955 & 0.561 \\
    Top 500 Counties  & \textminus{}2.131 & 0.694 & \textminus{}0.706 & \underline{0.988} &
        0.307 & 0.329 & 0.285 &  0.216 & 0.282 & 0.363 & 0.331 \\
    Watershed         & \textminus{}1.139 & 0.706 & \textminus{}0.641 & 0.982 &
        0.828 & 0.791 & 0.834 &  0.972 & 0.957 & 0.976 & 0.962 \\
    CAE               & \textminus{}0.834 & 0.465 & \textminus{}0.705 & 0.979 &
        1.106 & 1.129 & 1.136 &  1.006 & 0.965 & 0.980 & 0.909 \\
    ViT Autoencoder   & \textminus{}0.818 & 0.468 & \textbf{\textminus{}0.713} & 0.975 &
        1.118 & 1.149 & 1.142 &  1.001 & 0.970 & 0.988 & 0.915 \\
    Single-Scene      & \textminus{}0.881 & 0.434 & \textminus{}0.396 & \textbf{0.989} &
        1.099 & 1.144 & 1.108 &  0.954 & 0.940 & 0.959 & 0.928 \\
    SatSwinMAE        & \textminus{}0.767 & 0.450 & \textminus{}0.686 & 0.986 &
        1.091 & 1.120 & 1.116 &  1.008 & 0.962 & 0.978 & 0.915 \\
    SatMAE++          & \textminus{}0.842 & 0.493 & \textminus{}0.680 & 0.983 &
        1.111 & 1.144 & 1.143 &  0.922 & 0.944 & 1.000 & 0.889 \\
    SelectiveMAE      & \underline{\textminus{}0.886} & \underline{0.433} & \textminus{}0.695 & 0.975 &
        1.057 & 1.083 & 1.061 &  0.980 & 0.962 & 0.985 & 0.910 \\
    \midrule
    \textbf{TPAS}     & \textbf{\textminus{}0.905} & \textbf{0.413} & \underline{\textminus{}0.712} & 0.984 &
        1.114 & 1.133 & 1.133 &  0.988 & 0.973 & 0.983 & 0.941 \\
    \bottomrule
    \end{tabular*}
    \caption{Urban economic metrics in 2023 with boundaries fixed in 2020. All three TPAS output elasticities exceed one, and all four public service elasticities are below one.}
    \label{tab:fixed-2020-2023}
\end{minipage}\par\vspace{14pt}

\begin{minipage}{\textwidth}
    \captionsetup{type=table,skip=7pt}
    \centering
    \small
    \setlength{\tabcolsep}{3pt}
    \renewcommand{\arraystretch}{1.22}
    \begin{tabular*}{\textwidth}{@{\extracolsep{\fill}}lrrrrrrrrrrr@{}}
    \toprule
    & \multicolumn{1}{c}{\textbf{Zipf's law}} & \multicolumn{3}{c}{\textbf{Spatial metrics}} & \multicolumn{7}{c}{\textbf{Urban scaling laws}} \\
    \cmidrule(lr){2-2}\cmidrule(lr){3-5}\cmidrule(lr){6-8}\cmidrule(lr){9-12}
    Method & $\hat\beta$ & $D\!\downarrow$ & $\rho_E\!\downarrow$ & $R^2\!\uparrow$ & GDP & II & III & Pri. & Sec. & Beds & Off. \\
    \midrule
    Cities            & \textminus{}0.665 & 0.722 & \textminus{}0.527 & 0.920 &
        1.021 & 1.119 & 1.023 &  0.824 & 0.885 & 0.951 & 0.570 \\
    Top 500 Counties  & \textminus{}2.137 & 0.694 & \textminus{}0.704 & \underline{0.988} &
        0.373 & 0.364 & 0.327 &  0.258 & 0.357 & 0.429 & 0.389 \\
    Watershed         & \textminus{}1.144 & 0.706 & \textminus{}0.638 & 0.982 &
        0.826 & 0.797 & 0.827 &  0.974 & 0.953 & 0.964 & 0.967 \\
    CAE               & \textminus{}0.830 & 0.467 & \textminus{}0.702 & 0.979 &
        1.104 & 1.131 & 1.131 &  1.007 & 0.963 & 0.976 & 0.914 \\
    ViT Autoencoder   & \textminus{}0.813 & 0.470 & \textbf{\textminus{}0.710} & 0.975 &
        1.118 & 1.149 & 1.140 &  1.001 & 0.970 & 0.984 & 0.921 \\
    Single-Scene      & \textminus{}0.882 & 0.435 & \textminus{}0.394 & \textbf{0.989} &
        1.097 & 1.149 & 1.100 &  0.954 & 0.938 & 0.957 & 0.932 \\
    SatSwinMAE        & \textminus{}0.765 & 0.451 & \textminus{}0.683 & 0.986 &
        1.088 & 1.117 & 1.109 &  1.008 & 0.961 & 0.975 & 0.920 \\
    SatMAE++          & \textminus{}0.841 & 0.494 & \textminus{}0.677 & 0.983 &
        1.108 & 1.148 & 1.134 &  0.924 & 0.942 & 0.999 & 0.893 \\
    SelectiveMAE      & \underline{\textminus{}0.885} & \underline{0.432} & \textminus{}0.693 & 0.975 &
        1.056 & 1.091 & 1.053 &  0.982 & 0.961 & 0.981 & 0.914 \\
    \midrule
    \textbf{TPAS}     & \textbf{\textminus{}0.904} & \textbf{0.413} & \underline{\textminus{}0.709} & 0.984 &
        1.112 & 1.136 & 1.127 &  0.988 & 0.973 & 0.977 & 0.946 \\
    \bottomrule
    \end{tabular*}
    \caption{Urban economic metrics in 2024 with boundaries fixed in 2020. TPAS retains the lead on both the Zipf slope and industrial dissimilarity four years after delineation.}
    \label{tab:fixed-2020-2024}
\end{minipage}\par\vspace{10pt}
}]

\paragraph{City size distribution.}
TPAS yields the rank--size slope closest to $-1$ in all four years.
In 2021, the estimated slope is $-0.910$ for TPAS and $-0.889$ for SelectiveMAE, the strongest baseline.
By 2024, the corresponding slopes are $-0.904$ and $-0.885$.
Averaged over the four years, the absolute deviation from $-1$ is $0.093$ for TPAS and $0.113$ for SelectiveMAE, a reduction of 17.4\%.
The TPAS slope varies by only $0.006$ over the four years, even as the population estimates used to rank the regions change.

\paragraph{Industrial location.}
With fixed boundaries, each county accounts for a constant share of total metropolitan land.
Changes in industrial dissimilarity therefore reflect shifts in the distribution of industrial firms.
TPAS achieves the lowest $D$ in every year, averaging $0.414$ across the four years.
This is 5.0\% lower than the mean of $0.436$ for SelectiveMAE, the best baseline.
Even in 2024, the distribution of firms across counties aligns most closely with the land that TPAS identified from nighttime lights four years earlier.

\newpage

\paragraph{Employment and population gradients.}
The 2020 TPAS centers remain closely associated with concentrations of jobs and residents.
The correlation between secondary-sector employment density and distance to the nearest center ranges from $-0.719$ to $-0.709$.
TPAS ranks second in each year.
The fit of the population density gradient is equally stable.
These centers thus provide consistent reference points for monitoring how employment and population vary with distance.

\paragraph{Urban scaling.}
TPAS recovers all seven scaling relationships in each of the four years.
The three output elasticities range from $1.112$ to $1.137$, while the four public service elasticities range from $0.941$ to $0.989$.
In 2024, for example, the elasticity of GDP with respect to population is $1.112$, compared with $0.977$ for the number of beds in hospitals and health centers.
The fixed TPAS boundaries thus capture both higher output per resident and fewer beds per resident in larger metropolitan areas.
Planners can use these boundaries to compare service capacity per resident across metropolitan areas of different sizes over time.

\twocolumn[{%
\section{Societal Applications with TPAS}
\label{sec:societal-applications}

\begin{minipage}{\textwidth}
\noindent
TPAS traces recurring activity across administrative boundaries, revealing where cities share a potential service area.
We study the 500 most populous TPAS metropolitan areas in mainland China each year from 2020 to 2024.
We weight county totals for year-end population and licensed physicians by the share of each county's land inside each area.
\end{minipage}\par

\subsection{Cross-City Governance}
\label{sec:cross-city-governance}

\begin{minipage}{\textwidth}
    \captionsetup{type=figure}
    \centering
    \includegraphics[width=0.90\textwidth]{figs/persistent_city_links_regional_detail_2020-2024.pdf}%
    \caption{Potential partners for joint planning. Each red line links two cities that shared a TPAS metropolitan area in every year from 2020 to 2024. Each city accounted for at least 10\% of the shared area's population each year.}
    \label{app:persistent_city_links_regional_detail_2020-2024}
\end{minipage}\par\smallskip
}]

\paragraph{Shared service areas.}
A rail station and the neighborhoods it serves can lie in different cities.
To identify potential partners for transit planning, we overlay city boundaries on each TPAS metropolitan area.
We link two cities if each accounts for at least 10\% of the area's estimated population.

\begin{figure}[!ht]
    \centering
    \includegraphics[width=\columnwidth]{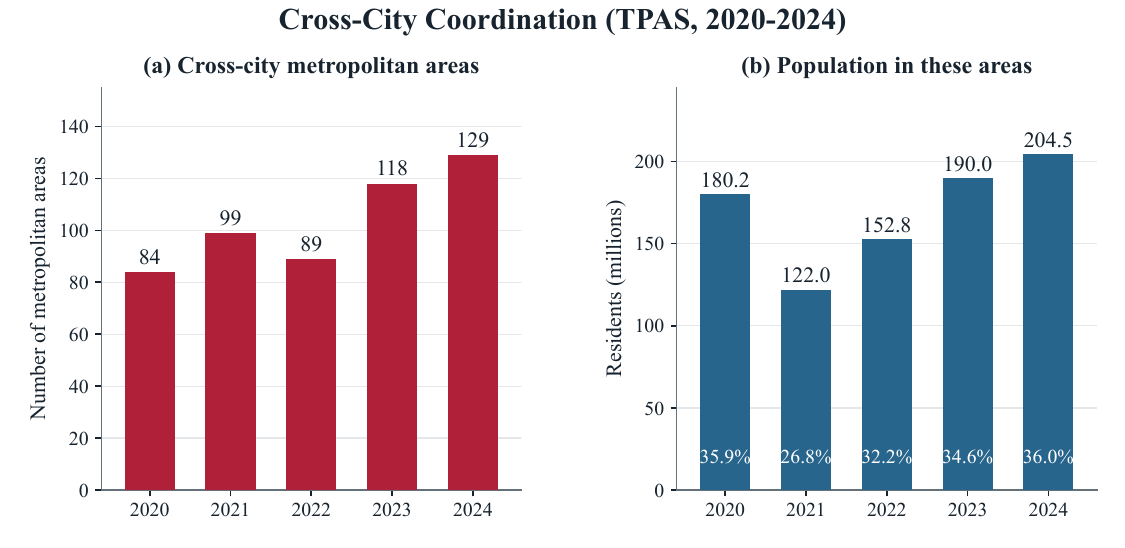}%
    \caption{Annual count of cross-city areas (left) and their population in millions and as a share of all metropolitan residents (right).}
    \label{cross_city_coordination_results_2020-2024}
\end{figure}

Each year, cross-city areas accounted for over a quarter of the population of all 500 metropolitan areas (Figure~\ref{cross_city_coordination_results_2020-2024}).
From 2021 to 2022, the number of qualifying areas fell from 99 to 89, yet their combined population rose from 122.0 to 152.8 million.
By 2024, 129 areas accounted for 204.5 million residents, or 36.0\% of the total.
The population of these areas gives planners a measure of how many residents could benefit from coordination.

\newpage

\begin{figure}[!ht]
    \centering
    \includegraphics[width=0.86\columnwidth]{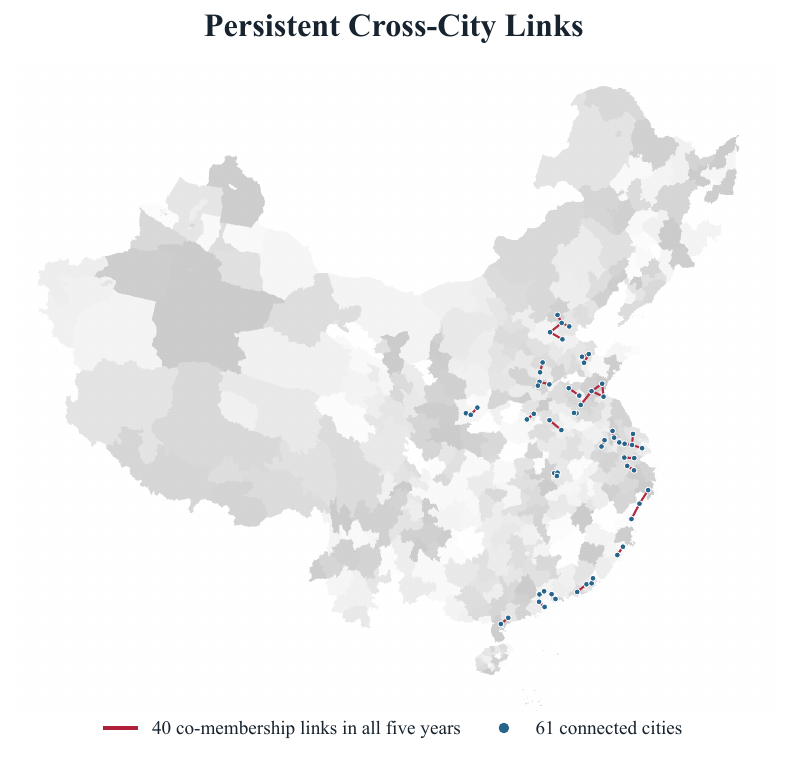}%
    \caption{Persistent links between cities across mainland China.}
    \label{persistent_city_links_tpas_2020-2024}
\end{figure}

\paragraph{Priorities for joint planning.}
Forty city pairs met the criterion every year, connecting 61 cities (Figure~\ref{persistent_city_links_tpas_2020-2024}).
TPAS links Langfang to both Beijing and Tianjin (Figure~\ref{app:persistent_city_links_regional_detail_2020-2024}).
Transit agencies could overlay bus routes on these footprints to find neighborhoods without service to nearby stations.
Each city's population share offers a starting point for dividing the cost of new connections.

\twocolumn[{%
\subsection{Healthcare Resource Allocation}
\label{sec:healthcare-allocation}

\begin{minipage}{\textwidth}
    \captionsetup{type=figure}
    \centering
    \includegraphics[width=\textwidth]{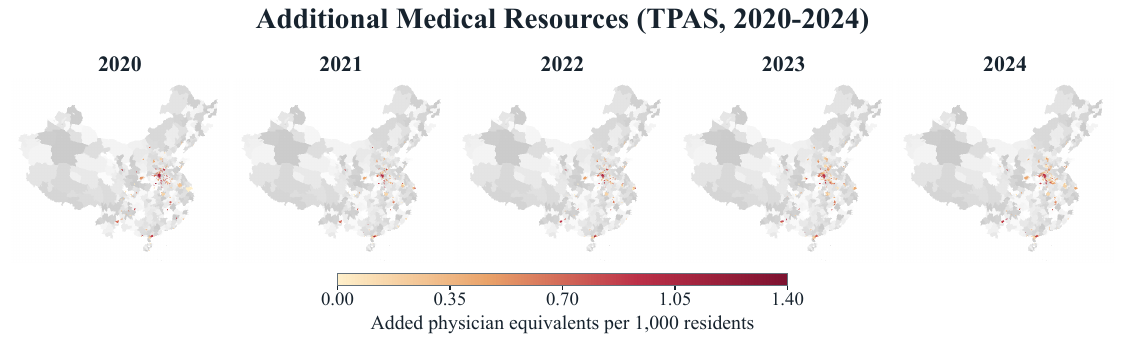}%
    \caption{Darker red indicates a larger proposed increase in physician equivalents per 1,000 residents in a TPAS metropolitan area.}
    \label{medical_allocation_maps_2020-2024}
\end{minipage}\par\medskip

\begin{minipage}{\textwidth}
    \captionsetup{type=figure}
    \centering
    \includegraphics[width=0.84\textwidth]{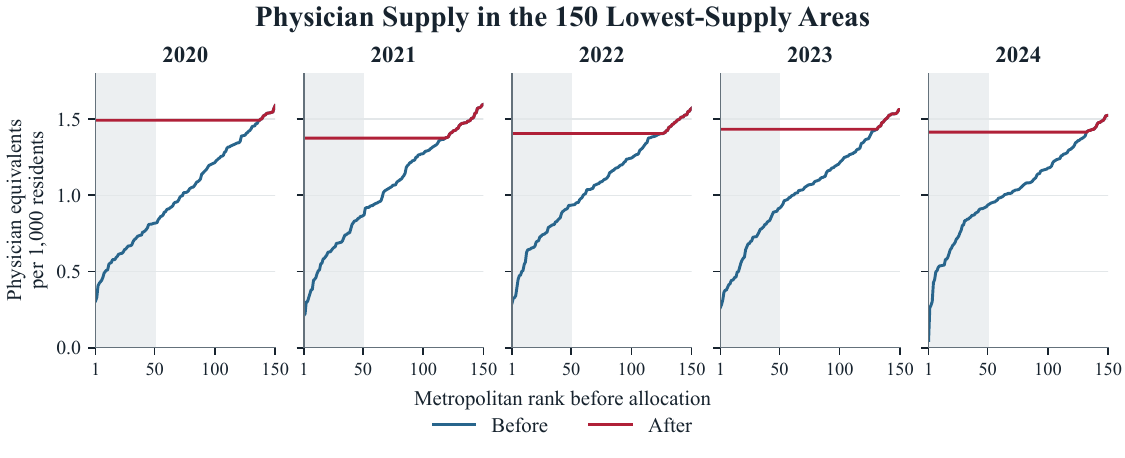}%
    \caption{The 150 least served areas, ranked by initial physician supply. Shading marks the 50 areas used to measure gains.}
    \label{medical_supply_profiles_2020-2024}
\end{minipage}\par\smallskip
}]

\paragraph{Prioritizing underserved areas.}
Residents of a metropolitan area may seek care in several counties.
TPAS lets health authorities compare the combined supply of physicians with the population of the same area.
We count licensed physicians in hospitals and health centers per 1,000 residents.
Each year, we simulate adding capacity equal to 5\% of the total physician workforce across all 500 areas.
We allocate this capacity in physician equivalents so that a physician's time can be shared.

We raise supply in the least served area until it matches the next lowest level.
We then raise supply in all areas at this level together, repeating the process until we have allocated all additional capacity.
The flat red segments in Figure~\ref{medical_supply_profiles_2020-2024} show the minimum supply achieved each year.

Each year, we identify the 50 areas with the lowest initial supply and compare their population-weighted mean supply before and after allocation.
Figure~\ref{medical_allocation_maps_2020-2024} shows where the shortfalls per resident are largest.
Multiplying each rate by the local population in thousands gives health authorities a staffing target they can meet through new posts or visiting physicians.

\newpage

\begin{figure}[!ht]
    \centering
    \includegraphics[width=\columnwidth]{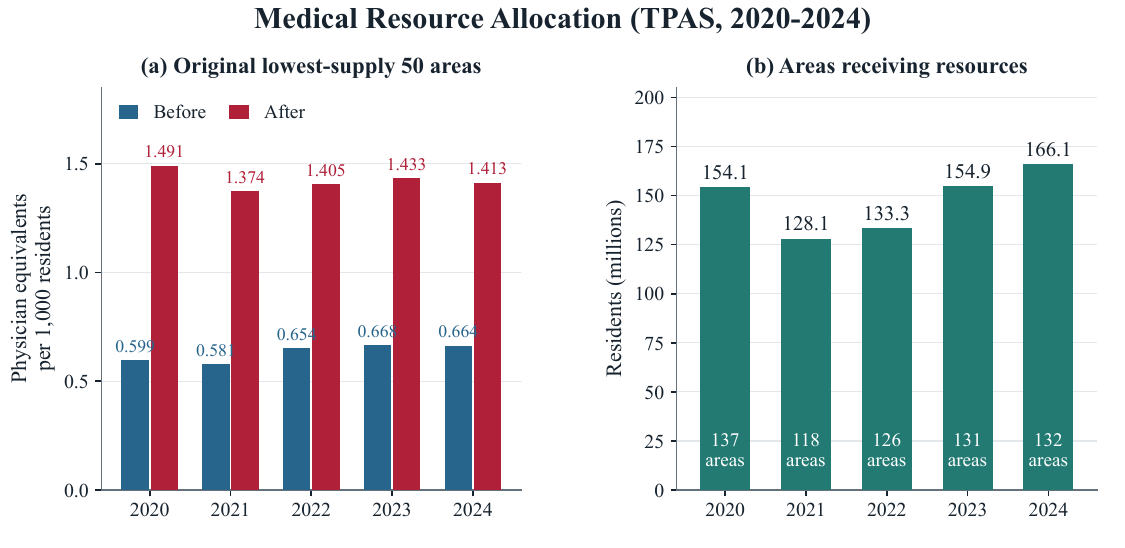}%
    \caption{Mean supply in the 50 least served areas (left) and population of all areas receiving additional capacity (right).}
    \label{medical_allocation_results_2020-2024}
\end{figure}

\paragraph{Gains for residents.}
With a 5\% increase in overall capacity, mean supply in the 50 least served areas more than doubles in every year (Figure~\ref{medical_allocation_results_2020-2024}).
In 2024, it rises from 0.664 to 1.413 physician equivalents per 1,000 residents.
The 2024 allocation would add capacity in 132 areas with a combined population of 166.1 million.

\twocolumn[{%
\subsection{Siting Emergency Supply Centers}
\label{sec:emergency-siting}

\begin{minipage}{\textwidth}
    \captionsetup{type=figure}
    \centering
    \includegraphics[width=0.80\textwidth]{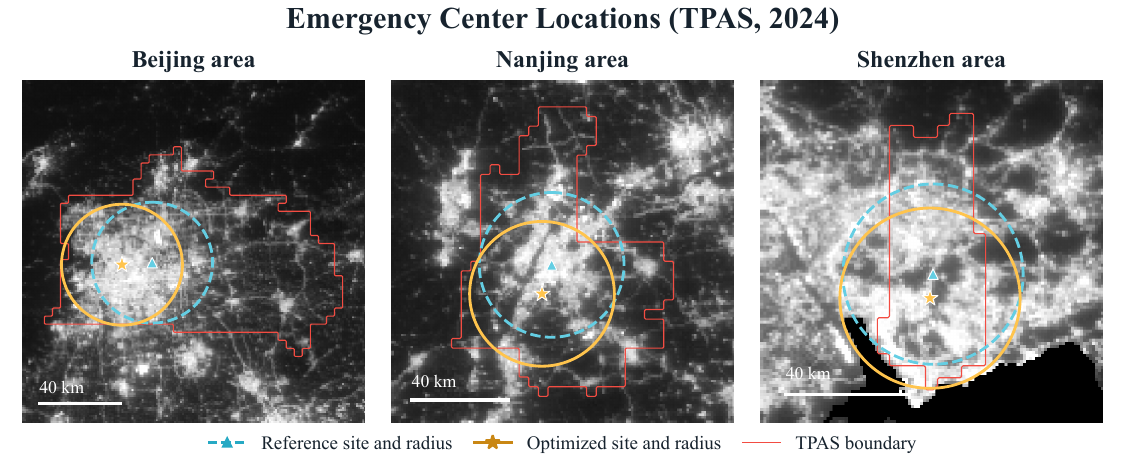}%
    \caption{The 30~km circles surround the reference sites (triangles) and proposed sites (stars). Red lines mark TPAS boundaries.}
    \label{emergency_center_examples_2024}
\end{minipage}\par\medskip

\begin{minipage}{\textwidth}
    \captionsetup{type=figure}
    \centering
    \includegraphics[width=0.87\textwidth]{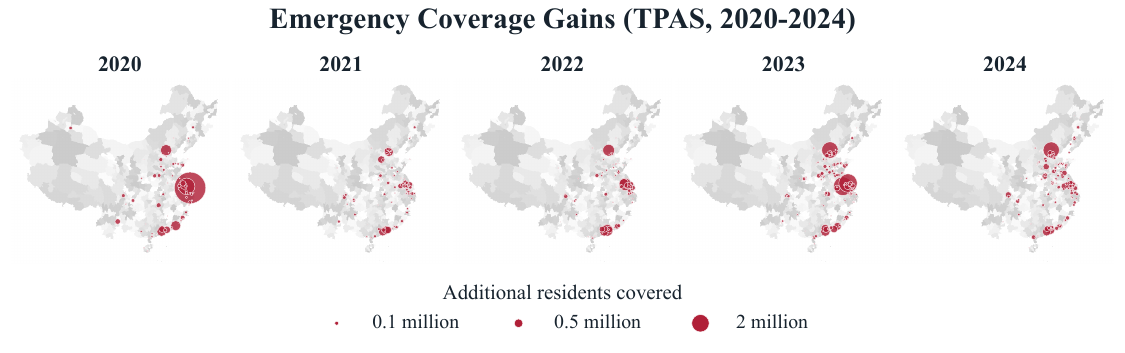}%
    \caption{Larger circles indicate greater gains in the number of metropolitan residents within 30~km of a supply center.}
    \label{emergency_coverage_gain_maps_2020-2024}
\end{minipage}\par\smallskip
}]

\paragraph{One center per metropolitan area.}
Each TPAS boundary defines where a center can be sited and which residents it serves.
We distribute each county's population uniformly over a 1~km grid.
In each populated 4~km cell, we choose as a candidate the 1~km pixel inside the area nearest the cell's population centroid.
The reference site is the candidate nearest the area's radiance-weighted center.
The proposed site covers the most residents of that area within a straight-line radius of 30~km.

\begin{figure}[!ht]
    \centering
    \includegraphics[width=\columnwidth]{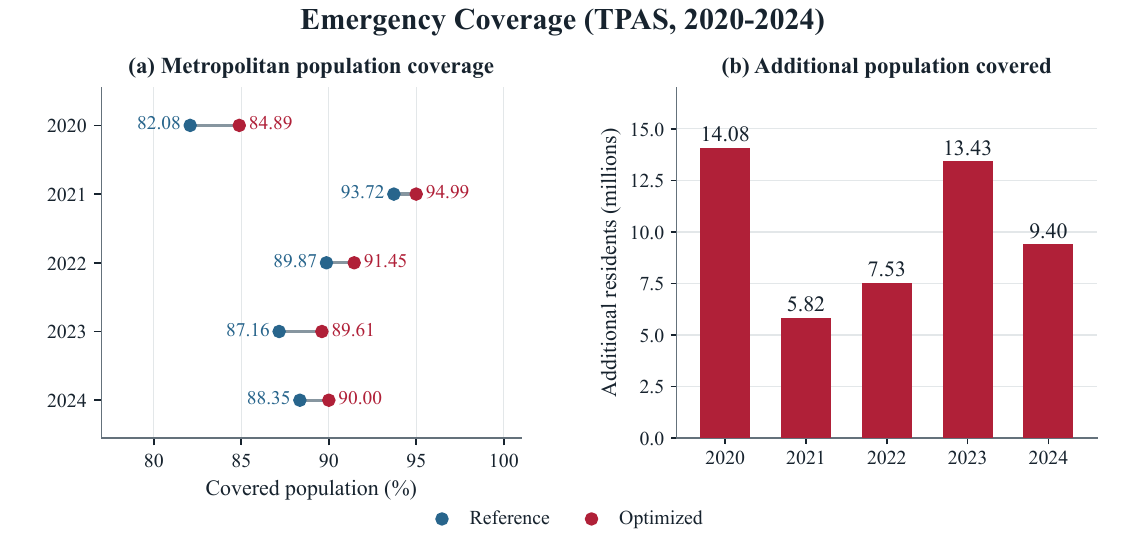}%
    \caption{At 30~km, the proposed sites increase coverage by 5.82 to 14.08 million residents per year across the 500 metropolitan areas.}
    \label{emergency_coverage_results_2020-2024}
\end{figure}

\newpage

\paragraph{Coverage gains.}
The proposed site lies west of the reference site in Beijing and south of it in Shenzhen (Figure~\ref{emergency_center_examples_2024}).
With 500 centers in both scenarios, estimated coverage in 2024 rises from 88.35\% to 90.00\%, a net gain of 9.40 million residents (Figure~\ref{emergency_coverage_results_2020-2024}).

\begin{figure}[!ht]
    \centering
    \includegraphics[width=\columnwidth]{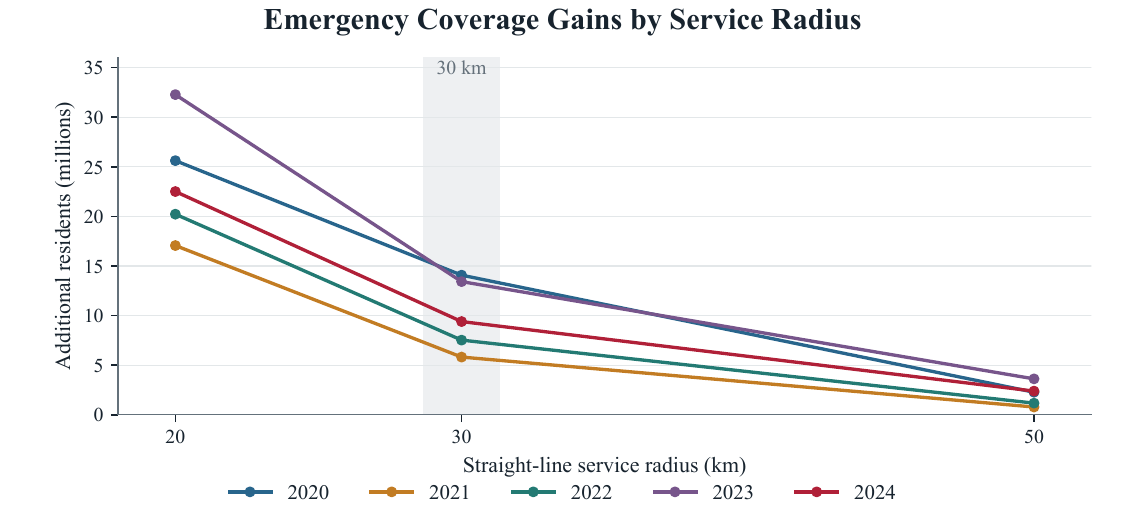}%
    \caption{Additional residents covered by optimizing sites at each service radius, relative to the reference sites at the same radius.}
    \label{emergency_service_radius_2020-2024}
\end{figure}

In every year, gains are largest at 20~km and persist at 50~km (Figure~\ref{emergency_service_radius_2020-2024}).
Figure~\ref{emergency_coverage_gain_maps_2020-2024} shows emergency planners where site choice could extend coverage to the most residents.
\par
\endgroup

\end{document}